%% file: main.tex
\documentclass{article}
\ifdefined\XeTeXversion
  \catcode"2019=\active
  \def’{\textquoteright}
\else
  \usepackage[utf8]{inputenc}
\fi
\usepackage[T1]{fontenc}
\usepackage[table]{xcolor}
\usepackage{microtype,graphicx,subcaption,booktabs}
\usepackage{hyperref}

\usepackage[preprint]{icml2027}

\makeatletter

\newcommand{\showInstitutions}{%
  \par\begingroup
  \centering\small
  \textsuperscript{1}\csname @affilname1\endcsname\quad
  \textsuperscript{2}\csname @affilname2\endcsname\quad
  \textsuperscript{3}\csname @affilname3\endcsname\par
  \endgroup
}

\renewcommand{\printAffiliationsAndNotice}[1]{%
  \global\icml@noticeprintedtrue
  \begingroup
  \renewcommand{\thefootnote}{}%
  \long\def\@makefntext##1{\noindent##1}%
  \footnotetext{%
    \raggedright
    #1\par
    \textsuperscript{\ensuremath{\dagger}}Corresponding author: \icmlcorrespondingauthor@text.
  }%
  \endgroup
}

\makeatother

\usepackage{amsmath,amssymb,amsfonts,mathtools,amsthm,bm,nicefrac}
\usepackage{tabularx,array,multirow,enumitem,adjustbox,needspace}
\input{math_commands.tex}

\newcommand{\PreserveBackslash}[1]{\let\temp=\\#1\let\\=\temp}
\newcolumntype{C}[1]{>{\PreserveBackslash\centering}p{#1}}
\newcolumntype{R}[1]{>{\PreserveBackslash\raggedleft}p{#1}}
\newcolumntype{L}[1]{>{\PreserveBackslash\raggedright}p{#1}}
\definecolor{oursblue}{RGB}{235,244,255}
\definecolor{oursgray}{RGB}{240,240,240}
\definecolor{revisiontext}{HTML}{8B1E1E}

\icmltitlerunning{CoSR: Memory-Efficient FP8 Training for Multitask Reinforcement Learning}

\begin{document}

\twocolumn[
  \icmltitle{CoSR: Memory-Efficient FP8 Training for Multitask Reinforcement Learning}

  \icmlsetsymbol{equal}{*}
  \icmlsetsymbol{corresponding}{\ensuremath{\dagger}}
  \icmlsetsymbol{comma}{,}

  \begin{icmlauthorlist}
    \icmlauthor{Yuliang Cai}{equal,inst1}
    \icmlauthor{Qiyang Zhou}{equal,inst1,comma,inst2}
    \icmlauthor{Yuanjian Wu}{inst1}
    \icmlauthor{Peng Wang}{inst1}
    \icmlauthor{Liang Ding}{inst3}
    \icmlauthor{Li Shen}{corresponding,inst1,comma,inst2}
  \end{icmlauthorlist}

  \icmlaffiliation{inst1}{Sun Yat-sen University}
  \icmlaffiliation{inst2}{Shenzhen Loop Area Institute}
  \icmlaffiliation{inst3}{Alibaba Group}

  \icmlcorrespondingauthor{Li Shen}{shenli6@mail.sysu.edu.cn}
  \vspace{4pt}

  \showInstitutions

  \vskip 0.2in
]

\printAffiliationsAndNotice{\icmlEqualContribution}
\raggedbottom

\input{section/ab}
\input{section/ch1}
\input{section/ch2}
\input{section/ch3}
\setcounter{topnumber}{1}
\input{section/ch4}
\setcounter{topnumber}{2}
\input{section/ch5}

\setlength{\bibsep}{4pt plus 1pt minus 1pt}
\bibliography{main}
\bibliographystyle{icml2027}

\clearpage
\appendix
\onecolumn
\input{section/appendix}

\end{document}

%% file: math_commands.tex
\def\eqref#1{equation~\ref{#1}}

\def\1{\bm{1}}

\DeclareMathAlphabet{\mathsfit}{\encodingdefault}{\sfdefault}{m}{sl}
\SetMathAlphabet{\mathsfit}{bold}{\encodingdefault}{\sfdefault}{bx}{n}



%% file: section/ab.tex
\begin{abstract}

FP8 reduces compute and memory costs in large-scale deep learning, but bootstrapping, nonstationary targets, and closed-loop feedback between policies and data distributions make deep reinforcement learning sensitive to low-precision perturbations.
High-capacity multitask critics further increase training-state memory costs.
We find that deterministic writeback in FP8-resident online actor--critic training can suppress updates smaller than the quantization step, degrading long-term performance.
Independent stochastic rounding (SR) preserves these updates in expectation but ignores error interactions in forward and backward matrix operations and Adam state updates, allowing locally unbiased noise to accumulate into substantial optimization perturbations.
We propose CoSR, an operator-aware joint SR framework.
CoSR uses forward/backward channel correlations and the coupled effects of Adam's first and second moments on update directions to coordinate correlations among rounding errors while preserving elementwise rounding probabilities and unbiasedness.
It requires no per-parameter compensation buffers, reducing persistent-state memory overhead; major weight matrices and Adam states reside in FP8.
Across diverse reinforcement-learning benchmarks, including DeepMind Control Suite and Meta-World, CoSR achieves performance comparable to the high-precision baseline while reducing training-state memory and peak GPU memory by 73.69\% and 62.84\%, respectively.
These savings enable wider critics, yielding substantial multitask performance gains under the same hardware budget.

\end{abstract}

%% file: section/ch1.tex
\begin{figure*}[t]
  \centering
  \begin{subfigure}[t]{0.32\linewidth}
    \centering
    \includegraphics[width=\linewidth]{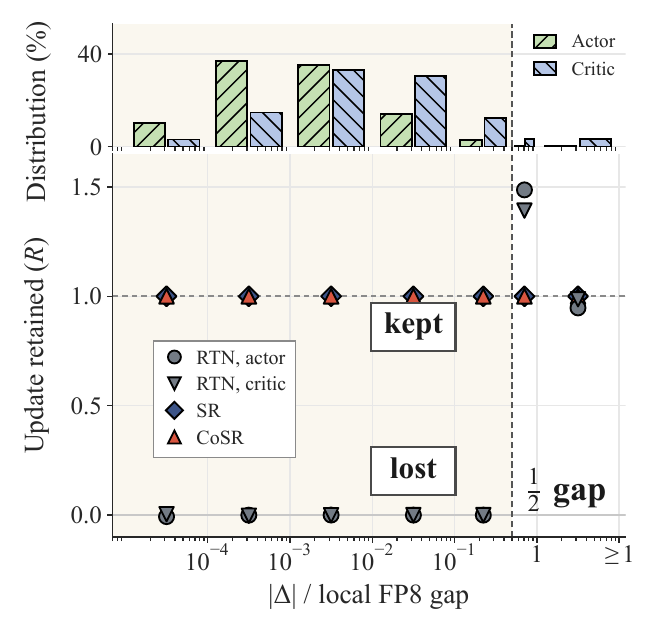}
    \caption{Update retention}
    \label{fig:cosr-update-response}
  \end{subfigure}\hfill
  \begin{subfigure}[t]{0.32\linewidth}
    \centering
    \includegraphics[width=\linewidth]{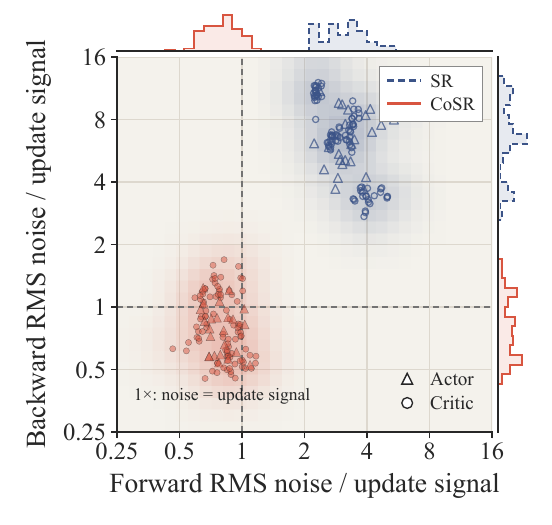}
    \caption{Weight noise}
    \label{fig:cosr-weight-noise}
  \end{subfigure}\hfill
  \begin{subfigure}[t]{0.32\linewidth}
    \centering
    \includegraphics[width=\linewidth]{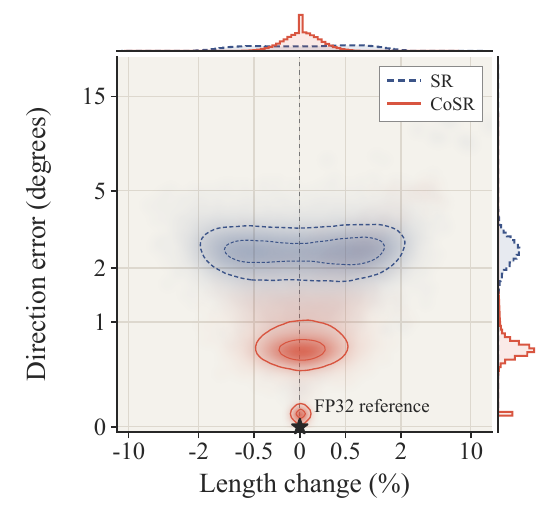}
    \caption{Adam distortion}
    \label{fig:cosr-adam-distortion}
  \end{subfigure}
  \caption{FP8 writeback. (a)~Retained update $R$ vs.\ $|\Delta|$ in units of the local FP8 gap; RTN drops half of sub-gap steps back and rounds the other half of sub-gap update to a full grid step, while SR and CoSR keep $R\!\approx\!1$. (b)~Forward/backward RMS rounding noise over the update (1$\times$~=~noise equals the update). (c)~Adam step length and direction vs.\ an FP32 reference.}
  \label{fig:cosr-mechanism}
\end{figure*}

\section{Introduction}
\label{sec:introduction}


Low-precision training reduces computation, data movement, and storage costs in neural network training by reducing the bit widths of numerical representations and arithmetic operations~\citep{micikevicius2017mixed,wang2018training}.
FP8~\citep{micikevicius2022fp8} has demonstrated its ability to improve training throughput and reduce GPU memory requirements in large-scale deep learning~\citep{peng2023fp8,xi2025coat}.
High-capacity value networks%
~\citep{nauman2026bigger,mclean2025multi}
and mixture-of-experts (MoE) architectures%
~\citep{hendawy2024multi,kong2025mastering}
have shown benefits in multi-task reinforcement learning.
This motivates extending low precision to the main computations
and persistent training states of online actor--critic methods
to reduce GPU memory and computational costs, thereby enabling
larger models to be trained under a fixed hardware budget.

However, this extension entails more than replacing data types. Online actor--critic learning introduces error-propagation paths.
The critic must track targets that change with the policy and target
network~\citep{lyle2023understanding,nikishin2022primacy},
while bootstrapping feeds prediction errors into subsequent
temporal-difference targets~\citep{fujimoto2018addressing,van2018deep}.
Critic errors can also alter action gradients, policy updates, and
future data collection, feeding back into value
learning~\citep{silver2014deterministic,lillicrap2015continuous}, affecting not only network predictions but also learning signals.

Prior work has demonstrated the feasibility of FP16 training in online reinforcement learning~\citep{bjorck2021low}, providing a basis for further reductions in training precision.
We use FP8 as the numerical format for storing parameters and the main optimizer states between iterations, reducing reliance on persistent high-precision copies.
This further reduces the storage required for training states, creating room to increase critic capacity and support multi-task learning under a fixed hardware budget. This could facilitate on-device adaptation as robots encounter new tasks and environments.

Yet FP8-resident training must preserve the small updates that drive learning.
Many actor and critic updates are smaller than half the local FP8 gap, as shown in the upper panel of Figure~\ref{fig:cosr-update-response}.
Deterministic round-to-nearest (RTN) rounds these updates away during writeback~\citep{croci2022stochastic,zamirai2020revisiting}, leaving weights unchanged and preventing small changes from accumulating.
This loss appears as zero update retention ($R=0$) in the lower panel.
Stochastic rounding (SR), by contrast, preserves these updates in expectation ($R=1$)~\citep{croci2022stochastic,gupta2015deep}, allowing even these small changes to contribute to learning.

But preserving scalar expectations does not control how rounding errors combine~\citep{suresh2022correlated}.
In actor and critic networks, weight errors combine across channels, perturbing forward outputs and backpropagated input gradients.
The blue SR points in Figure~\ref{fig:cosr-weight-noise} exceed $1\times$ on both axes: rounding noise exceeds the update-induced signal.
For Adam~\citep{kingma2014adam}, first- and second-moment errors interact through nonlinear normalization, distorting update length and direction.
As figure~\ref{fig:cosr-adam-distortion} shows, SR's blue distribution lies away from the FP32 reference at the origin.

\textbf{To address these computational errors while retaining
expected updates, we propose CoSR, an operator-aware framework
for joint stochastic rounding}.
CoSR preserves each element's SR distribution while organizing
correlations among rounding errors to promote cancellation
in the relevant operations.
\textbf{\emph{For the actor and critic}}, it coordinates weight rounding using
forward and backward channel correlations.
\textbf{\emph{For Adam}}, it jointly rounds the two moment estimates according
to their coupled effect on the normalized update.
The three panels illustrate the goal of this design:
preserving expected update retention
(Figure~\ref{fig:cosr-update-response}) while reducing
forward/backward noise and bringing Adam updates closer
to the FP32 reference relative to independent SR
(Figures~\ref{fig:cosr-weight-noise}
and~\ref{fig:cosr-adam-distortion}).
For the slowly tracking target network, we additionally use
relative lag encoding to improve the resolution of soft updates.
Together, these components keep the main training states
resident in FP8 using compact statistics and no dense
compensation buffers, reducing memory and computation cost, enabling jointly training 165 tasks with larger models under fixed hardware budget and improve the overall success rate . Contributions are as follows:
\begin{itemize}[leftmargin=*,itemindent=0pt,labelsep=0.5em]
    \item \textbf{Operator-aware joint rounding.}
    We propose CoSR, which preserves SR marginals and provably
    minimizes forward/backward perturbation risks within fixed
    $2\times2$ blocks and coordinatewise linearized Adam-update
    error. With relative target encoding, it keeps main training
    states in FP8 without dense compensation.

    \item \textbf{Effective and efficient FP8 training.}
    CoSR performs comparably to BRC-FP32 on
    Meta-World-50~\citep{yu2020meta},
    DMC-Hard~\citep{tassa2018deepmind}, and
    HumanoidBench-Medium~\citep{sferrazza2024humanoidbench}.
    Using Blackwell-native FP8 tensor operations on NVIDIA RTX PRO 6000 GPUs, CoSR reduces persistent-state and peak GPU memory by 73.69\% and 62.84\%, respectively, while lowering end-to-end training time and maintaining high-precision-level performance.

    \item \textbf{Scaling under a fixed memory budget.}
    At comparable peak training memory, CoSR doubles critic width from 4096 to 8192, improving MT50, DMC, and ShadowHand scores by
    11\%--14\% in 165-task joint training without extra interactions. This demonstrates the practical value of low-precision RL by translating memory savings into greater model capacity under real hardware constraints.
\end{itemize}

%% file: section/ch2.tex
\section{Related Work}
\label{sec:related-work}

\begin{figure*}[t]
\centering
\includegraphics[width=\linewidth]{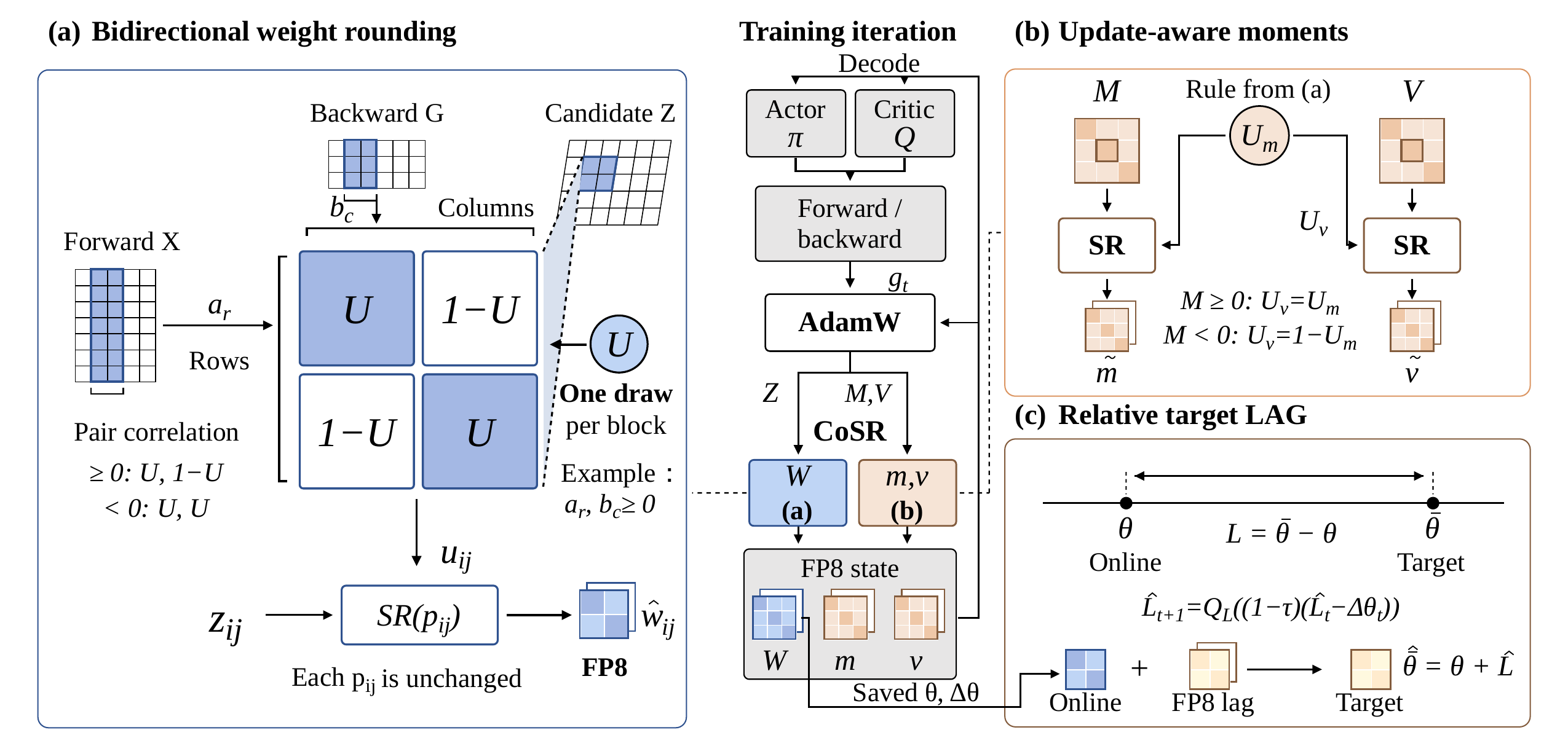}
\caption{Overview of CoSR. (a) Weight rounding couples
randomness using forward and backward correlations;
(b) moment rounding couples AdamW moments according to
the first-moment sign; (c) relative target LAG stores the
target--online parameter difference in FP8 for target
reconstruction. The central panel illustrates how these
three components interact within each training iteration.}
\label{fig:cosr framework}
\end{figure*}

\subsection{Multi-Task Reinforcement Learning}

Multi-task reinforcement learning (MTRL) aims to solve multiple
tasks with a shared agent~\citep{yang2020multi,sodhani2021multi}.
A central challenge of MTRL is to transfer useful knowledge
while limiting interference between tasks.
PCGrad~\cite{yu2020gradient} and PaCo~\cite{sun2022paco}
address this challenge through gradient projection and learned
parameter sharing. Among MoE approaches, MOORE promotes a
diversity of shared representations~\citep{hendawy2024multi},
while M3DT scales offline multi-task learning through expert
expansion~\citep{kong2025mastering}.
BRC~\cite{nauman2026bigger} further shows that high-capacity,
regularized value networks can support effective online learning
across diverse tasks. However, scaling these networks increases
the GPU memory required for weights, optimizer states, and target
networks. Building on BRC, we study how FP8 training supports
larger multitask models and stronger learning performance under limited
memory.

\subsection{Low-Precision Training and Rounding}

Low-precision training reduces computational cost~\cite{micikevicius2017mixed,wang2018training}
and saves memory by compressing optimizer states, gradients,
and activations~\cite{dettmers20218,peng2023fp8,xi2025coat}.
However, quantization can discard small updates.
ECO~\cite{nikdan2026eco} compensates weight quantization
errors through momentum feedback,
FlashOptim~\cite{ortiz2026flashoptim} encodes weight residuals
with integer correction codes and reconstructs weights during
updates, while SR~\cite{croci2022stochastic} preserves small
updates in expectation through probabilistic rounding to
neighboring values. Rounding can target computational goals:
Correlated Quantization~\cite{suresh2022correlated} coordinates
randomness to reduce distributed mean estimation error,
whereas signed-SR$_\varepsilon$~\cite{xia2022influence}
biases rounding toward descent. However, element-wise
unbiasedness alone does not guarantee small perturbations
in forward and backward computations. CoSR couples rounding errors to limit these perturbations.

\subsection{Low-Precision Reinforcement Learning}

FP16RL~\cite{bjorck2021low} stabilizes half-precision SAC
through numerical reformulations and Kahan compensation for
critic parameter updates and target soft updates. ActorQ in
QuaRL~\cite{krishnan2019quarl} quantizes rollout policies and
parameter broadcasts to accelerate inference and reduce
communication costs while retaining a full-precision learner.
Jet-RL~\cite{xi2026jet} aligns FP8 quantization between LLM
training and rollouts to mitigate numerical discrepancies
between the two stages while retaining BF16 master weights.
Repeated quantization of persistent training states can
accumulate errors across successive optimization steps.
We study repeated FP8 writeback of persistent states in
online actor--critic training. Alongside coordinated weight
and Adam-state rounding, LAG encodes targets relative to
online parameters to better represent their slow soft updates.

%% file: section/ch3.tex
\section{Method}
\label{sec:method}

To address small-update information loss under deterministic rounding and joint errors overlooked by independent SR, we propose \textbf{CoSR (Coordinated Stochastic Rounding)}, an operator-aware joint FP8 rounding framework (Figure~\ref{fig:cosr framework}) for online actor--critic training. CoSR preserves elementwise SR probabilities while coordinating rounding errors according to subsequent computations. With the main weight matrices and Adam states stored as one FP8 code per element and no dense compensation, CoSR matches high-precision training performance at low storage and computational cost.

\subsection{Preliminaries}

For the actor \(\pi_\phi\) and online critic \(Q_\theta\), we store the main weight matrices and their Adam moments in FP8:
\begin{align}
W &= s_W\odot C_W,
\qquad C_W\in\mathbb F_8,
\label{eq:fp8-weight}\\
\widetilde m &= s_m\odot C_m,
\qquad \widetilde v=s_v\odot C_v.
\label{eq:fp8-moments}
\end{align}
\(\mathbb F_8\) denotes the FP8 value set, each state uses a separate scale, and \(\odot\) broadcasts scales over blocks.

We retain the actor--critic objectives~\citep{haarnoja2018soft} and AdamW updates~\citep{loshchilov2017decoupled}, use FP8 GEMM operands~\citep{sun2019hybrid}, and apply CoSR at writeback. Rounding uses decoded values on scale-defined
grids~\citep{rouhani2023microscaling}. For \(z\) between adjacent
grid points \(z^-<z^+\), SR returns \(z^+\) if
\(U<p(z)=(z-z^-)/(z^+-z^-)\), and \(z^-\) otherwise, where
\(U\sim\mathcal U(0,1)\); exactly representable values are unchanged.
Our analysis conditions on grids selected before sampling and
assumes no saturation.

For fixed candidates, quantization grids, and coefficients \(a_i\), rounding errors \(e_i=\widehat z_i-z_i\) induce a dot-product perturbation \(\delta=\sum_i a_i e_i\), with
\begin{equation}
\mathbb E[\delta^2]
=
\sum_i a_i^2\mathbb E[e_i^2]
+
2\sum_{i<j}a_i a_j\mathbb E[e_i e_j].
\label{eq:linear-perturbation}
\end{equation}

With fixed SR marginals, the first term is constant, so negative weighted cross terms reduce the mean-squared perturbation. CoSR couples sampling using forward and backward channel correlations and local sensitivities of the update direction to Adam moments, promoting error cancellation while preserving elementwise unbiasedness.

\subsection{Bidirectional Weight Rounding}
\label{sec:weight-cosr}

\subsubsection{Forward and Backward Risks}

Consider a linear layer \(Y=XW\), where \(X\in\mathbb R^{B\times d_{\mathrm{in}}}\) is the input, \(W\in\mathbb R^{d_{\mathrm{in}}\times d_{\mathrm{out}}}\) is the weight matrix, and \(B\) is the batch size. Denote the output cotangent by \(G=\partial\mathcal L/\partial Y\in\mathbb R^{B\times d_{\mathrm{out}}}\). Let \(Z\) be the candidate weights produced by the optimizer and \(\widehat W\) be the weights after writeback, with rounding error \(E=\widehat W-Z\).

Fixing the effective forward input \(X\) and backward operand \(G\) recorded in the current step, the weight error causes the following respective perturbations, from which we define the forward and backward-input perturbation risks:
\begin{equation}
\begin{aligned}
\Delta Y&=XE,
&\mathcal R_f&=\mathbb E\|XE\|_F^2,\\
\Delta(dX)&=GE^\top,
&\mathcal R_b&=\mathbb E\|GE^\top\|_F^2.
\end{aligned}
\label{eq:weight-risks}
\end{equation}

The expectations here are taken only over the rounding randomness newly generated in the current step. The actor and critic use the same risk definitions, but each uses \(X,G\) produced by its own network and loss.

Expanding these two objectives gives
\begin{equation}
\begin{aligned}
\|XE\|_F^2&=\operatorname{tr}(E^\top X^\top XE),\\
\|GE^\top\|_F^2&=\operatorname{tr}(EG^\top GE^\top).
\end{aligned}
\label{eq:weight-risk-traces}
\end{equation}

Thus, the input-channel inner products \(X^\top X\) and output-gradient-channel inner products \(G^\top G\) naturally become the coefficients of the rounding-error cross terms. We do not explicitly construct the full Gram matrices, but extract only the inner products of adjacent channels:

\begin{equation}
a_r
=
\left\langle X_{:,2r},X_{:,2r+1}\right\rangle,
\qquad
b_c
=
\left\langle G_{:,2c},G_{:,2c+1}\right\rangle.
\label{eq:channel-inner-products}
\end{equation}

\(a_r\) controls the rounding relationship between weights in two adjacent rows of the same column to reduce forward perturbations; \(b_c\) controls the rounding relationship between weights in two adjacent columns of the same row to reduce backward-input perturbations. The statistics are computed directly from the current forward and backward operands and reused for the current parameter writeback.

\subsubsection{Local Random Coupling}

A \(2\times2\) block is the smallest rectangular block containing
both a same-column pair relevant to the forward risk and a
same-row pair relevant to the backward-input risk. The signs of
the associated channel inner products determine the preferred
dependence, while their magnitudes weight the corresponding
pairwise contributions to the risks.

We partition the weight matrix into non-overlapping \(2\times2\) blocks. For each block \((r,c)\), we independently generate \(U_{rc}\sim\mathcal U(0,1)\) and define row and column flip flags \(f_r=\mathbf1[a_r\ge0]\) and \(k_c=\mathbf1[b_c\ge0]\). For positions \(i,j\in\{0,1\}\) within a block, let \(\phi_{ij}=(if_r)\oplus(jk_c)\), and construct

\begin{equation}
V_{2r+i,\,2c+j}
=
\begin{cases}
U_{rc},&\phi_{ij}=0,\\
1-U_{rc},&\phi_{ij}=1.
\end{cases}
\label{eq:weight-coupling}
\end{equation}

where \(\oplus\) denotes exclusive OR. Each position then performs rounding using its own upward-rounding probability \(p_{ij}\).

When the input inner product is positive, adjacent weights in the same column use complementary random numbers; when it is negative, they use a common random number. The output-gradient inner product determines the random-number relationship between weights in the same row according to the same rule. For example, when both \(a_r,b_c\) are positive, the random-number layout is \(\bigl[\begin{smallmatrix}U_{rc}&1-U_{rc}\\1-U_{rc}&U_{rc}\end{smallmatrix}\bigr]\).

This layout simultaneously satisfies the vertical and horizontal complementarity requirements. Since both \(U_{rc}\) and \(1-U_{rc}\) follow a uniform distribution, each weight retains its original SR marginal distribution. Rounding within a block is jointly determined by the forward and backward statistics, but the weights are rounded only once, during persistent writeback after the optimizer update.

\subsubsection{Bidirectional Perturbation Guarantees}

\textbf{Proposition 1: Bidirectionally Optimal Coupling within a Fixed Local Block Partition.}
Fix \(X,G,Z\) and the quantization grid. Consider all joint rounding distributions that preserve the scalar SR marginals, use the same \(2\times2\) block partition, and are independent across blocks; denote this set by \(\mathcal P_2\). The CoSR construction \(P^\star\) in \eqref{eq:weight-coupling} simultaneously satisfies

\begin{equation}
\begin{aligned}
\mathcal R_f(P^\star)&=\min_{P\in\mathcal P_2}\mathcal R_f(P),\\
\mathcal R_b(P^\star)&=\min_{P\in\mathcal P_2}\mathcal R_b(P).
\end{aligned}
\label{eq:weight-optimality}
\end{equation}

In particular, independent SR belongs to \(\mathcal P_2\), and therefore \(\mathcal R_f^{\mathrm{CoSR}}\le\mathcal R_f^{\mathrm{SR}}\) and \(\mathcal R_b^{\mathrm{CoSR}}\le\mathcal R_b^{\mathrm{SR}}\).

The two vertical edges of a block share \(a_r\), and the two horizontal edges share \(b_c\). Therefore, the row and column flips in \eqref{eq:weight-coupling} can simultaneously attain the covariance extrema required by all four edges. Covariances between diagonal positions do not enter either risk and thus introduce no additional conflicts. The full proof is provided in Appendix~\ref{app:cosr_weight}.

With the scalar SR marginals fixed, CoSR and independent SR have
the same expected weight reconstruction error
\(\mathbb E\|E\|_F^2\). Their operator risks can nevertheless differ
because the entrywise errors interact differently through the
cross-channel terms in \(X^\top X\) and \(G^\top G\). These guarantees
therefore reflect \textbf{reorganizing error directions at the
same scalar rounding precision}.

\subsection{Update-Aware Adam State Rounding}

Network weights affect learning through matrix multiplication, whereas the first- and second-moment Adam states jointly determine the preconditioned update. Separately minimizing the reconstruction errors of \(m,v\) does not necessarily minimize the update error produced by their combination. We therefore apply CoSR to the Adam states of the actor and critic.

\subsubsection{AdamW Update Semantics}

Let the current decoded states be \(\widetilde m_t,\widetilde v_t\) and the gradient be \(g_t\). Denote the bias-correction factors by \(c_{1,t+1}=1-\beta_1^{t+1}\) and \(c_{2,t+1}=1-\beta_2^{t+1}\). The candidate states, update direction, and weight candidate are computed according to the original AdamW rule\citep{loshchilov2017decoupled}:
\begin{equation}
\begin{aligned}
M_{t+1}&=\beta_1\widetilde m_t+(1-\beta_1)g_t,\\
V_{t+1}&=\beta_2\widetilde v_t+(1-\beta_2)g_t^2,\\
u_{t+1}&=\frac{M_{t+1}/c_{1,t+1}}{\sqrt{V_{t+1}/c_{2,t+1}}+\epsilon},\\
Z_{t+1}&=W_t-\eta_t\left(u_{t+1}+\lambda W_t\right).
\end{aligned}
\label{eq:adamw-update}
\end{equation}
where \(\eta_t\) is the learning rate and \(\lambda\) is the weight decay coefficient. This process preserves Adam's moment estimation and bias-correction structure.

We first compute the current weight candidate \(Z_{t+1}\) using \(M_{t+1},V_{t+1}\) before they are requantized, and then jointly round the moment states and store them for subsequent iterations. Thus, CoSR changes how the recursive states are written back, rather than adding a new correction term to the original AdamW update.

\subsubsection{Joint Moment Rounding}

For a single coordinate, let \(F(M,V)\) denote the Adam direction
map in \eqref{eq:adamw-update}. To guide moment writeback for
subsequent iterations, we use its linearized distortion under
writeback errors \(e_m,e_v\) as a local surrogate:
\begin{equation}
\delta u_{\mathrm{lin}}
=
\alpha e_m+\beta e_v,
\qquad
\alpha=\frac{\partial F}{\partial M},
\quad
\beta=\frac{\partial F}{\partial V}.
\label{eq:adam-linearization}
\end{equation}

When \(V>0\), \(\alpha>0\) and \(\operatorname{sign}(\beta)=-\operatorname{sign}(M)\). Therefore, when \(M>0\), errors of the same sign in the first and second moments have opposite effects on the update direction; when \(M<0\), the corresponding beneficial relationship becomes oppositely directed coupling. We use

\begin{equation}
U_v=
\begin{cases}
U_m,&M\ge0,\\
1-U_m,&M<0.
\end{cases}
\label{eq:adam-coupling}
\end{equation}

We round \(M,V\) to FP8 using separate scales and their respective
SR probabilities. We construct the spatial field \(U_m\) using
Section~\ref{sec:weight-cosr} and obtain \(U_v\) from
\eqref{eq:adam-coupling}.

\textbf{Proposition 2: Optimal Coupling for the Linearized Adam Surrogate.}
Fix candidate moments \(M,V\) with \(V>0\), their quantization
grids, and scalar SR marginals. Among all couplings of \(e_m,e_v\)
at a single coordinate, \eqref{eq:adam-coupling} minimizes
\(\mathbb E[(\delta u_{\mathrm{lin}})^2]\), and therefore
\begin{equation}
\mathbb E\!\left[(\delta u_{\mathrm{CoSR,lin}})^2\right]
\le
\mathbb E\!\left[(\delta u_{\mathrm{SR,lin}})^2\right].
\label{eq:adam-linear-bound}
\end{equation}

This follows from the same covariance-extremum principle as
Proposition 1; see Appendix~\ref{app:cosr_adam} for the proof.

The choice between shared and complementary uniforms at each
coordinate depends only on the sign of \(M\). Sensitivity magnitudes
affect the surrogate risk, but its minimizing covariance is
selected by the sign of \(\alpha\beta\). Each moment retains its own
scale and SR probability, so the construction coordinates
writeback through the update map without altering either scalar
distribution.

\begin{figure*}[!t]
\centering
\includegraphics[width=\linewidth]{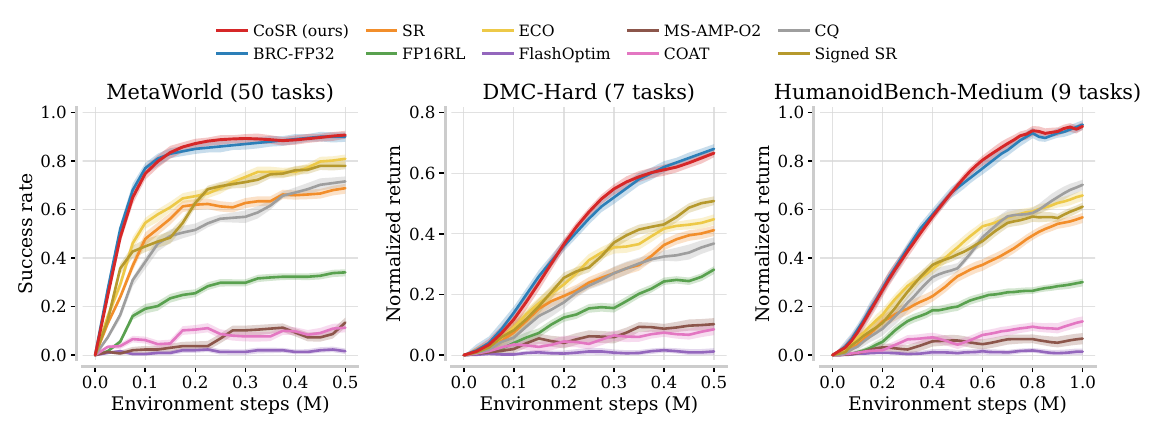}
\caption{Learning curves on the three benchmarks across five random seeds. Shaded regions represent the $95\%$ confidence intervals. CoSR exhibits learning dynamics comparable to those of the full-precision baseline across all three benchmarks.}
\label{fig:learning-curves}
\end{figure*}

\subsection{Storage Overhead}

For a weight matrix, the rule for each input-channel pair is shared by all output columns, and the rule for each output-gradient-channel pair is shared by all input rows. Therefore, a \(d_{\mathrm{in}}\times d_{\mathrm{out}}\) weight matrix requires only \(d_{\mathrm{in}}/2+d_{\mathrm{out}}/2\) sign statistics, without storing a compensation matrix of the same shape. Rounding random numbers are generated based on the training step and parameter identifier and are not retained as historical states. The same applies to coordinated rounding of Adam states. The auxiliary statistics encode relationships between rounding
decisions rather than numerical corrections to individual
parameters. For a square weight matrix of width \(d\), the
construction uses \(d\) sign statistics to coordinate \(d^2\)
entries. Their storage therefore grows linearly with layer width,
while the weight and moment matrices grow quadratically, making
the relative metadata footprint smaller for wider layers.

\subsection{Lag-Based Target Soft Updates}

The target critic constructs learning targets using only forward propagation and follows the online critic through \(\bar\theta_{t+1}=(1-\tau)\bar\theta_t+\tau\theta_{t+1}\). Direct FP8 storage must resolve small increments \(\tau(\theta_{t+1}-\bar\theta_t)\) at the full parameter scale. FP16 RL~\citep{bjorck2021low} uses Kahan summation~\citep{kahan1965pracniques} with a compensation matrix as large as the network. We instead store the target's relative lag with one FP8 code per element and a separate dynamic scale:
\begin{equation}
L_t=\bar\theta_t-\theta_t,
\qquad
\widehat{\bar\theta}_t=\theta_t+\widehat L_t.
\label{eq:lag-representation}
\end{equation}
The networks share their initial parameters, giving \(L_0=0\). We reuse existing online parameters as the reconstruction reference and define \(\Delta\theta_t=\theta_{t+1}-\theta_t\) from \textbf{the actual online displacement after CoSR writeback}. This keeps the lag and its reference consistent. The lag update and reconstructed target satisfy
\begin{align}
\widehat L_{t+1}
&=Q_L\!\left((1-\tau)(\widehat L_t-\Delta\theta_t)\right),
\label{eq:lag-update}\\
\widehat{\bar\theta}_{t+1}
&=(1-\tau)\widehat{\bar\theta}_t
+\tau\theta_{t+1}
+\varepsilon^L_{t+1}.
\label{eq:lag-error}
\end{align}
Here, \(Q_L\) encodes the lag in FP8, and \(\varepsilon^L_{t+1}\) is its quantization error. Before quantization, the recurrence is algebraically equivalent to the original soft update (Appendix~\ref{app:cosr_lag}).

When the target closely tracks the online critic, lag encoding
uses a dynamic range matched to their difference rather than
to the full parameter values. Subtracting \(\Delta\theta_t\)
re-expresses the previous reconstructed target relative to the
updated online weights without changing that target;
multiplication by \(1-\tau\) then performs the soft update in
this representation. With fixed online parameters, the
unquantized lag contracts by \(1-\tau\), expressing the target's
approach to the online reference. CoSR coordinates writeback
errors, while LAG adapts the encoding reference to target soft
updates.


%% file: section/ch4.tex
\section{Experiments}
\label{sec:experiments}

We implement CoSR within BRC~\cite{nauman2026bigger}, a multitask reinforcement learning framework with high-capacity critics, and evaluate it across multiple benchmarks against representative baselines.

\subsection{Experimental Setup}
\label{sec:experiment-setup}

\paragraph{Benchmarks and Protocol.}
Following BRC's task splits and training settings, we use MetaWorld-50 (MT50), DMC-Hard, and HumanoidBench-Medium (HB-Medium), with per-task budgets of 500K, 500K, and 1M steps, respectively. All experiments use five seeds, with matched architectures, batch sizes, and update frequencies within each benchmark. Evaluation uses 10 episodes per task every 25K steps. All experiments run on NVIDIA RTX PRO 6000 Blackwell Server Edition GPUs.

\paragraph{Comparison Methods.}
Except for BRC-FP32, all baselines use FP8 main-weight storage within BRC. We compare with high-precision BRC (BRC-FP32) \cite{nauman2026bigger}, SR, the half-precision RL method FP16RL \cite{bjorck2021low}, the training state compression methods ECO \cite{nikdan2026eco}, FlashOptim \cite{ortiz2026flashoptim}, MS-AMP O2 (FP8-LM) \cite{peng2023fp8}, and COAT \cite{xi2025coat}, and the rounding methods Correlated Quantization \cite{suresh2022correlated} and signed-SR$_\varepsilon$ \cite{xia2022influence}. For fair comparison, Appendix Table~\ref{tab:app_baseline_precision} reports the FP8-adapted baseline configurations, while Table~\ref{tab:app_original_precision} provides additional results under the methods’ original precision settings.

\paragraph{Evaluation Metrics.}
We report final success rates on MT50 and normalized returns on DMC-Hard and HB-Medium. Scores are averaged equally across tasks per seed, then across seeds, with $95\%$ confidence intervals from bootstrapped seed-level averages~\cite{agarwal2021deep}. We measure persistent state size, matched-configuration peak GPU memory, and post-warmup synchronized update latency. State size covers weights, Adam moments, targets, scales, and master or compensation states; latency excludes compilation, environment interaction, and evaluation.

\enlargethispage{\baselineskip}
\paragraph{Agentic RL.}
We use GRPO~\citep{shao2024deepseekmath} to train
Qwen2.5-0.5B-Instruct on Sokoban~\citep{SchraderSokoban2018}
for 200 iterations and Qwen3-8B on WebShop~\citep{yao2022webshop}
for 100 iterations. Each iteration samples 16 trajectories
per task instance across eight instances. CoSR stores MLP
weights and their Adam moments in FP8. Success rate measures
the fraction of successfully completed episodes, and training
memory includes weights, Adam moments, and quantization scales.
Results are averaged over five seeds.

\subsection{Performance and Resource}
\label{sec:performance-efficiency}

\begin{figure}[t]
\centering
\includegraphics[width=\linewidth]{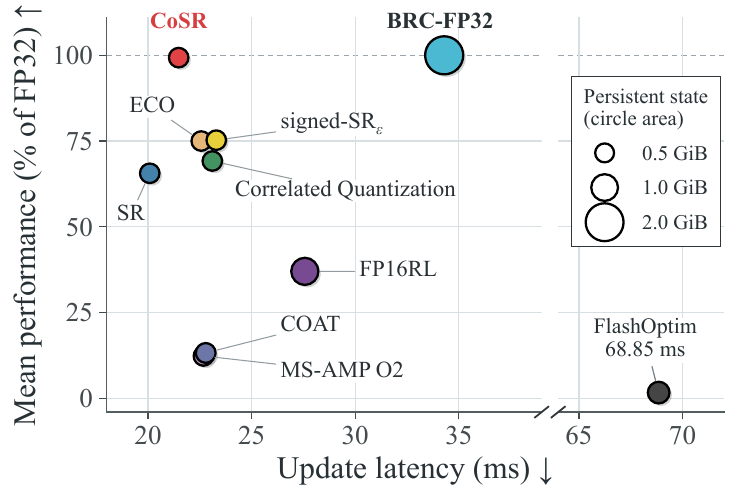}
\caption{Performance-resource trade-off on MT50 across methods. All results shown above are averaged over five random seeds.}
\label{fig:memory tradeoff}
\end{figure}

Figure~\ref{fig:memory tradeoff} compares persistent-state memory, update latency, and mean performance, computed by equally averaging the final-score ratios to BRC-FP32 across the three benchmarks. Bubble area represents persistent-state memory, and the horizontal axis reports MT50 update latency. Several low-precision methods have similar state sizes but markedly different learning performance. CoSR remains close to the high-precision performance reference while requiring smaller persistent states and lower update latency than BRC-FP32, achieving an excellent balance between learning performance and required resources overall.

On MT50, CoSR reduces persistent-state memory and peak GPU memory by $73.69\%$ and $62.84\%$. Peak usage includes temporary buffers, whereas persistent-state size measures storage used by retained training states. This enables wider models within the same memory budget (Section~\ref{sec:memory-budget-scaling}).

Figure~\ref{fig:learning-curves} shows CoSR tracking BRC-FP32 and outperforming other low-precision baselines in our FP8 storage setting. Several mechanisms may contribute. Independent SR is scalar-unbiased but leaves weighted errors uncoordinated. FP16RL's FP8 compensation may not fully recover small updates. ECO can lose error feedback when requantizing corrected momentum. FlashOptim's grid coarsens with FP8 weight spacing, so small updates may round away. Quantizing MS-AMP O2's second moments from FP16 to FP8 may perturb Adam's denominator. COAT's separate moment expansions can compound residual errors in $m/(\sqrt{v}+\epsilon)$. Correlated Quantization promotes cancellation in averages, not necessarily under signed, nonuniform network coefficients. signed-SR$_\varepsilon$ can reinforce inaccurate descent directions when critic quantization distorts gradients. CoSR preserves SR marginals, coordinating weight and moment errors for downstream computations; LAG better represents slow target updates. Detailed result table is in Appendix~\ref{app:main_results_table}.

\subsection{Ablation Study}
\label{sec:ablations}

\begin{table}[t]
\centering
\caption{MT50 ablation results averaged over five random seeds.}
\label{tab:ablations}
\small
\setlength{\tabcolsep}{5pt}
\renewcommand{\arraystretch}{1.0}
\begin{tabular}{@{}cccc@{}}
\toprule
Weights & \shortstack{Adam\\states} & LAG &
\shortstack{Success\\(\%) $\uparrow$} \\
\midrule
             &              &              & $68.8_{[66.5,70.6]}$ \\
$\checkmark$ &              &              & $72.5_{[71.0,73.6]}$ \\
             & $\checkmark$ &              & $75.6_{[72.5,76.7]}$ \\
             &              & $\checkmark$ & $75.4_{[73.9,77.3]}$ \\
$\checkmark$ & $\checkmark$ &              & $83.7_{[81.2,86.1]}$ \\
$\checkmark$ &              & $\checkmark$ & $84.2_{[82.5,86.9]}$ \\
             & $\checkmark$ & $\checkmark$ & $84.8_{[82.1,87.0]}$ \\
\midrule
$\checkmark$ & $\checkmark$ & $\checkmark$ & $\mathbf{90.7}_{[89.2,92.5]}$ \\
\bottomrule
\end{tabular}
\setlength{\abovecaptionskip}{3pt}
\end{table}
Table~\ref{tab:ablations} evaluates all $2^3$ combinations of coordinated weight rounding, coordinated Adam-state rounding, and LAG on MetaWorld-50 (MT50). The weight and Adam-state settings apply to both the actor and critic. Checkmarks indicate enabled modules. Disabled rounding modules use independent SR, while disabling LAG stores absolute target parameters in FP8. We report final success rates averaged equally over 50 tasks and five seeds. All configurations share the FP8 target format, scale update rule, target rounding strategy, and forward computation precision.

Single-module configurations achieve $72.5$--$75.6\%$ success and two-module combinations reach $83.7$--$84.8\%$, versus $90.7\%$ for the full configuration. Weight rounding affects predictions and gradients, Adam-state rounding affects preconditioned updates, and LAG affects target tracking and hence bootstrapped targets. Disabling each module in turn lowers success to $84.8\%$, $84.2\%$, and $83.7\%$: drops of $5.9$, $6.5$, and $7.0$ percentage points, respectively. LAG raises success from $68.8\%$ to $75.4\%$ alone and from $83.7\%$ to $90.7\%$ with both rounding modules enabled. Thus, coordination improves learning beyond independent SR, while LAG provides more gains by improving
target tracking.

\subsection{Scaling under Memory Budget}
\label{sec:memory-budget-scaling}

\begin{figure}[t]
\centering
\includegraphics[width=0.82\linewidth]{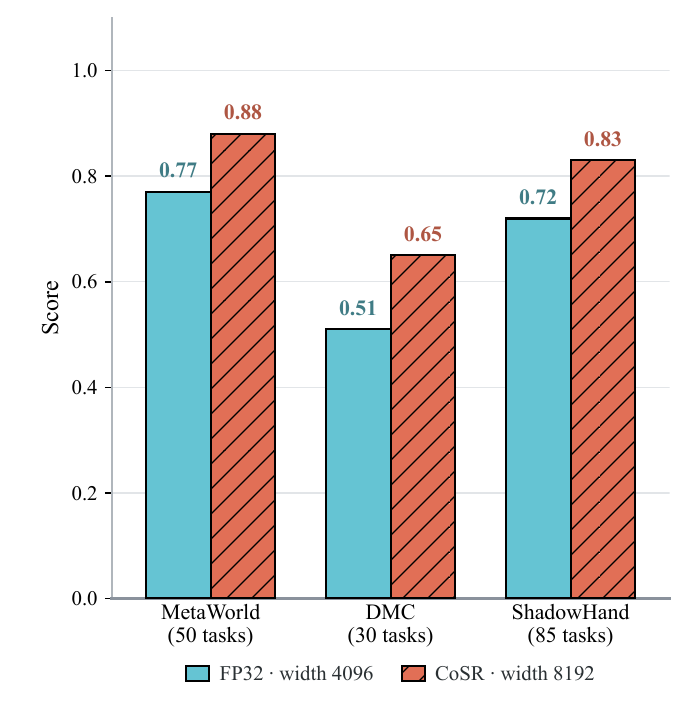}
\caption{Scaling on 165 tasks at same peak GPU memory.}
\label{fig:scaling}
\end{figure}
To evaluate model scaling under a fixed memory budget, we compare BRC-FP32 with a critic width of $4096$ against CoSR with a width of $8192$, using the former's peak JAX-allocated training memory as the budget reference. Both models jointly train on $165$ tasks: $50$ from MT50, $30$ from DMC, and $85$ from ShadowHand~\citep{huang2021generalization}. All other experimental settings are identical, with 1M environment steps per task. To control for model width, we additionally evaluate BRC-FP32 and independent SR at a critic width of $8192$, with results reported in Appendix~\ref{app:capacity_table}.

Figure~\ref{fig:scaling} shows improvements across all three task groups at approximately matched peak memory. MT50 success increases from $0.77$ to $0.88$, while DMC and ShadowHand average scores rise from $0.51$ to $0.65$ and from $0.72$ to $0.83$. CoSR thus doubles the critic width and improves multitask performance without additional environment interactions. Since peak memory includes activations and temporary buffers of the wider network, these results demonstrate that persistent-state savings translate into greater model capacity within the same memory budget. Specifically, the critic parameter count increases from
136.2M to 540.7M. This represents a nearly fourfold increase in model capacity
at approximately the same peak GPU memory budget.

\subsection{End-to-End Training Time}

\begin{figure}[htbp]
    \centering
    \includegraphics[width=\columnwidth]{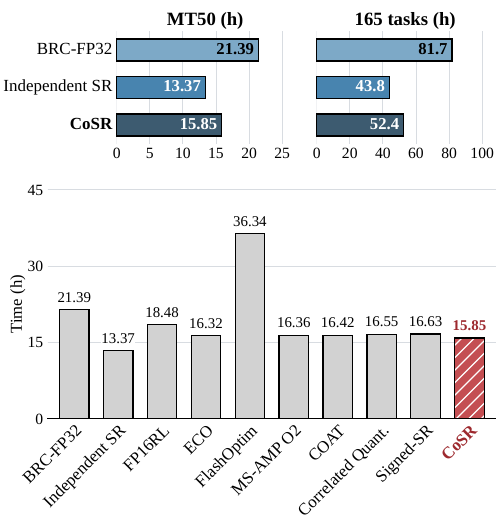}
    \caption{End-to-end training time including environment
    sampling, evaluation, and updates.
    \textit{Top:} Five-seed means on MT50 and 165 tasks.
    \textit{Bottom:} MT50 comparison across all methods.}
    \label{fig:end_to_end}
\end{figure}

Figure~\ref{fig:end_to_end} shows that CoSR reduces
end-to-end training time relative to BRC-FP32 by 25.9\% on MT50
and 35.9\% on 165 tasks. Independent SR is faster but
achieves only 68.8\% success on MT50, compared with
90.7\% for CoSR and 90.0\% for BRC-FP32. On 165 tasks, CoSR saves 29.3 hours over BRC-FP32
and cuts peak memory from 12.57 to 4.65~GiB.
On each of the three task groups, its score is within
0.01 of BRC-FP32. In both settings, CoSR gives up
some of the speed of independent SR for near-FP32
performance while retaining its memory savings.

\subsection{Single-Task Evaluation}
\label{sec:single_task}

To further evaluate the effectiveness of CoSR in single-task
reinforcement learning, we compare CoSR with full-precision BRC
on six individual tasks from MetaWorld, DMC, and HumanoidBench.
We evaluate each task over five random seeds and report their means.

\begin{figure}[t]
\centering
\includegraphics[width=\linewidth]{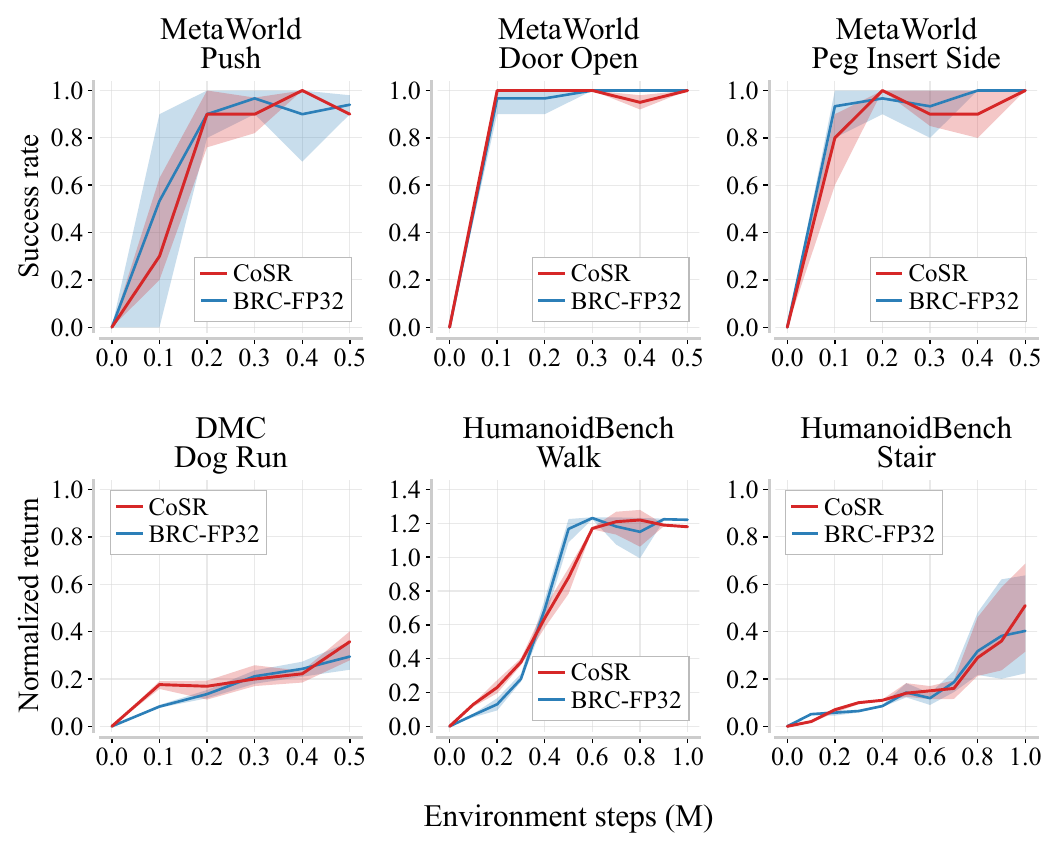}
\caption{Single-task learning curves of CoSR and full-precision
BRC across six tasks over five random seeds.}
\label{fig:single_task}
\end{figure}

Figure~\ref{fig:single_task} shows that CoSR exhibits learning
trends similar to those of full-precision training across all six
tasks. On MetaWorld, CoSR achieves 100\% success on both Door Open
and Peg Insert Side, and 90\% on Push, compared with 94\% for full
precision. On the locomotion tasks, CoSR achieves a slightly lower
final return on Walk but higher returns on Dog Run and Stair.
Overall, CoSR achieves single-task performance comparable to
full-precision training, demonstrating its effectiveness beyond
multitask settings.

\subsection{Agentic RL Experiments}

To further evaluate the applicability of CoSR to large language
models, we compare CoSR with full-precision GRPO on two
multi-turn agentic RL tasks, Sokoban and WebShop. We apply
CoSR to the MLP weights, which account for the majority of
model parameters, and their corresponding Adam moments,
storing both in FP8.

\begin{table}[t]
    \centering
    \caption{Agentic reinforcement learning results averaged over five random seeds; 95\% confidence intervals are reported, too.}
    \label{tab:agentic_rl}
    \setlength{\tabcolsep}{5pt}
    \renewcommand{\arraystretch}{1.15}
    \resizebox{\columnwidth}{!}{%
    \begin{tabular}{lcc}
        \toprule
        Method &
        Success (\%) $\uparrow$ &
        Training memory (GiB) $\downarrow$ \\
        \midrule
        \multicolumn{3}{c}{\textit{Sokoban
        (Qwen2.5-0.5B-Instruct)}} \\
        \midrule
        Full precision &
        $36.39_{[26.95,\,48.44]}$ &
        5.52 \\
        CoSR &
        $\mathbf{44.82}_{[37.85,\,52.11]}$ &
        \textbf{2.92} \\
        \midrule
        \multicolumn{3}{c}{\textit{WebShop
        (Qwen3-8B)}} \\
        \midrule
        Full precision &
        $61.72_{[57.46,\,68.11]}$ &
        91.54 \\
        CoSR &
        $\mathbf{65.85}_{[62.31,\,71.64]}$ &
        \textbf{46.45} \\
        \bottomrule
    \end{tabular}%
    }
\end{table}

Table~\ref{tab:agentic_rl} shows that CoSR achieves higher
mean success rates than full-precision training on both tasks
while substantially reducing training-state memory. On Sokoban,
CoSR improves the success rate from 36.39\% to 44.82\% and
reduces training-state memory by 47.13\%. On WebShop, the
success rate increases from 61.72\% to 65.85\%, while
training-state memory decreases by 45.09~GiB. These results extend the benefits of
CoSR from continuous control to multi-turn agentic RL with
large language models.

One possible explanation for the higher mean success rates
is the implicit regularization induced by stochastic rounding.
\citet{ozkara2025stochastic} show that SR introduces an implicit
regularization term that depends on quantization spacing and
gradients in gradient descent, and report improvements over
mixed-precision training in LLM pretraining. CoSR preserves
the scalar SR marginals while coordinating rounding errors
in weights and Adam moments to reduce forward and backward
perturbations and optimizer update distortion. This coordination
may retain the regularization benefits of SR while limiting
interference with learning signals. We leave a deeper
investigation of the relationship between CoSR and implicit regularization to future work.

\par

%% file: section/ch5.tex
\section{Conclusion}
We presented CoSR, an operator-aware joint rounding framework for FP8 online actor--critic training. CoSR preserves elementwise SR probabilities while coordinating weight and Adam-state rounding errors according to downstream computations. LAG complements this design by encoding target parameters relative to online parameters, improving the representation of slow soft updates. Experiments on MetaWorld-50, DMC-Hard, and HumanoidBench-Medium demonstrate near-FP32 performance with reduced persistent-state memory, peak memory, and update latency. CoSR enables larger, more capable multitask models under the same memory budget through low-precision training.

\paragraph{Limitation.}
Activation and temporary-buffer costs still constrain model scaling despite persistent-state savings. Extension to lower-precision formats and further
investigating its regularization effects remain directions for future work.


%% file: section/appendix.tex
\clearpage

\section{CoSR Training Algorithm}
\label{app:cosr-algorithm}

\begin{algorithm}[ht]
  \caption{CoSR: Coordinated Stochastic Rounding}
  \label{alg:cosr}
  \small
  \begin{algorithmic}
    \STATE \textbf{Input:} Minibatch $\mathcal B$, critic $\theta$, actor $\phi$,
           Adam states $s_\theta,s_\phi$,
           target lag $\widehat L$, and temperature $\alpha$.
    \STATE \textbf{Hyperparameter:} Target update rate $\tau$.

    \STATE $(g_\theta,X_\theta,G_\theta) \gets
           \mathrm{Backprop}_\theta\!\left(
           \mathcal L_{\mathrm{critic}}(\mathcal B;\bar\theta=\theta+\widehat L)\right)$
    \STATE $(\theta^+,s_\theta) \gets
           \mathrm{CoSRStep}(\theta,s_\theta,g_\theta,X_\theta,G_\theta)$
           \hfill $\triangleright$ Critic update
    \STATE $\widehat L \gets \mathrm{RTN}_8\!\left(
           (1-\tau)[\widehat L-(\theta^+-\theta)]\right)$,
           then $\theta \gets \theta^+$
           \hfill $\triangleright$ LAG writeback
    \STATE $(g_\phi,X_\phi,G_\phi) \gets
           \mathrm{Backprop}_\phi\!\left(
           \mathcal L_{\mathrm{actor}}(\mathcal B;\theta)\right)$
    \STATE $(\phi,s_\phi) \gets
           \mathrm{CoSRStep}(\phi,s_\phi,g_\phi,X_\phi,G_\phi)$
           \hfill $\triangleright$ Actor update
    \STATE Update $\alpha$ using the policy entropy.

    \STATE \medskip
    \STATE \textbf{Function} $\mathrm{CoSRStep}(w,(m,v),g,X,G)$
    \STATE $(Z,M,V) \gets \mathrm{AdamW}(w,m,v,g)$
           \hfill $\triangleright$ Weight and moment candidates
    \FOR{each weight matrix and its layer operands $(X,G)$}
      \STATE $a_r \gets \langle X_{:,2r},X_{:,2r+1}\rangle$ for each row pair $r$,
             and $b_c \gets \langle G_{:,2c},G_{:,2c+1}\rangle$ for each column pair $c$.
      \FOR{each $2\times2$ block $(r,c)$}
        \STATE Draw fresh independent $u_w,u_m \sim \mathcal U(0,1)$.
        \FOR{each offset $(i,j)\in\{0,1\}^2$}
          \STATE $p \gets (2r+i,2c+j)$,
                 \quad $f \gets (i\,\mathbf{1}[a_r\geq 0])
                              \oplus (j\,\mathbf{1}[b_c\geq 0])$.
          \STATE $(U_w,U_m) \gets
                 \begin{cases}
                   (u_w,u_m),     & f=0,\\
                   (1-u_w,1-u_m), & f=1.
                 \end{cases}$
          \STATE $U_v \gets 1-U_m$ if $M_p<0$, else $U_v \gets U_m$.
          \STATE $(w^+_p,m^+_p,v^+_p) \gets
                 \bigl(\mathrm{SR}_8(Z_p,U_w),\,
                       \mathrm{SR}_8(M_p,U_m),\,
                       \mathrm{SR}_8(V_p,U_v)\bigr)$.
        \ENDFOR
      \ENDFOR
    \ENDFOR
    \STATE \textbf{return} $(w^+,(m^+,v^+))$
  \end{algorithmic}
\end{algorithm}

\section{Benchmarks, baselines, and experimental settings}
\label{app:benchmarks}

The main experiment uses three multi-task settings: Meta-World-50 (MT50),
DMC-Hard, and HumanoidBench-Medium (HB-Medium). The capacity-scaling
experiment jointly trains on 165 tasks from MT50, a 30-task DMC collection,
and an 85-object ShadowHand collection. Table~\ref{tab:app_budgets}
summarizes the training budgets. The task collections follow
BRC~\citep{nauman2026bigger}; the original benchmarks and their roles in
our evaluation are described below.

\begin{table}[htbp]
\centering
\caption{Training budgets per random seed. Total interactions are the
number of tasks multiplied by the per-task training budget and exclude
evaluation episodes.}
\label{tab:app_budgets}
\small
\begin{tabularx}{\linewidth}{@{}l r r r X@{}}
\toprule
Setting & Tasks & Steps/task & Total steps & Reported metric \\
\midrule
MT50 & 50 & 500K & 25M & Success rate \\
DMC-Hard & 7 & 500K & 3.5M & Normalized return \\
HB-Medium & 9 & 1M & 9M & Normalized return \\
Joint capacity scaling & 165 & 1M & 165M & Separate score for each task group \\
\bottomrule
\end{tabularx}
\end{table}

\subsection{Meta-World-50}
\label{app:metaworld}

Meta-World is a MuJoCo-based collection of 50 robotic manipulation tasks
with a shared tabletop setting and robot embodiment~\citep{yu2020meta,todorov2012mujoco}.
Its tasks include reaching and object transport, opening and closing
articulated objects, pressing buttons, inserting pegs, and using tools.
Although many tasks share motions such as reaching and grasping, their
contact patterns and goal conditions differ. This combination makes MT50
useful for evaluating whether a shared agent can retain diverse skills
while reusing common representations.

\begin{figure}[htbp]
\centering
\includegraphics[width=\linewidth]{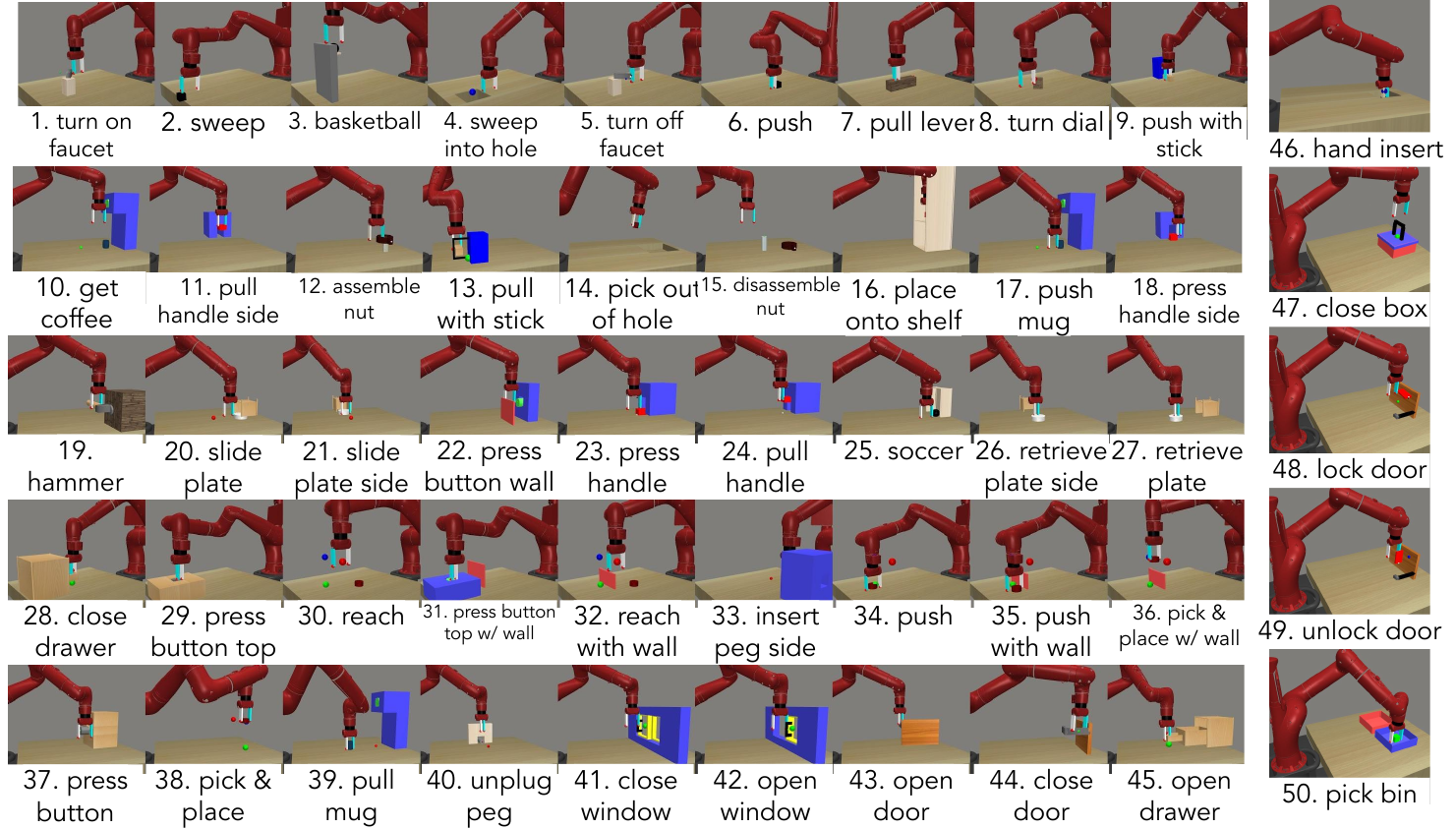}
\caption{The 50 Meta-World tasks.}
\label{fig:app_metaworld}
\end{figure}

We use the multi-task MT50 setting, in which all 50 tasks participate in
both training and evaluation. Each task receives 500K training interactions in the main comparison
and 1M in the joint capacity-scaling experiment. We report the equally
weighted mean of the task success rates. Figure~\ref{fig:app_metaworld}
illustrates the task diversity; Table~\ref{tab:app_mt50_tasks} lists the
task names.

\subsection{DeepMind Control Suite}
\label{app:dmc}

The DeepMind Control Suite provides continuous-control environments in
MuJoCo, spanning different articulated bodies and control objectives
\citep{tassa2018deepmind,tunyasuvunakool2020dm_control}. Tasks within a domain reuse
a body while varying the required behavior, such as maintaining a
standing posture or moving at a target speed. This permits comparisons
across both related behaviors and different dynamics.

Our main comparison uses DMC-Hard: four dog tasks
(\texttt{stand}, \texttt{walk}, \texttt{trot}, and \texttt{run}) and
three humanoid tasks (\texttt{stand}, \texttt{walk}, and \texttt{run}).
These seven tasks require coordinated control
of the dog or humanoid body. We allocate 500K interactions per task and
report the mean normalized return.

The joint 165-task experiment instead uses the 30 DMC tasks listed in
Table~\ref{tab:app_dmc30_tasks}. This collection includes the task
extensions used in BRC's diverse-embodiment setting, including backward
locomotion and three-link reaching. These 30 tasks receive 1M interactions
each. Their task list is distinct from the seven-task DMC-Hard collection.

\begin{figure}[htbp]
\centering
\includegraphics[width=\linewidth]{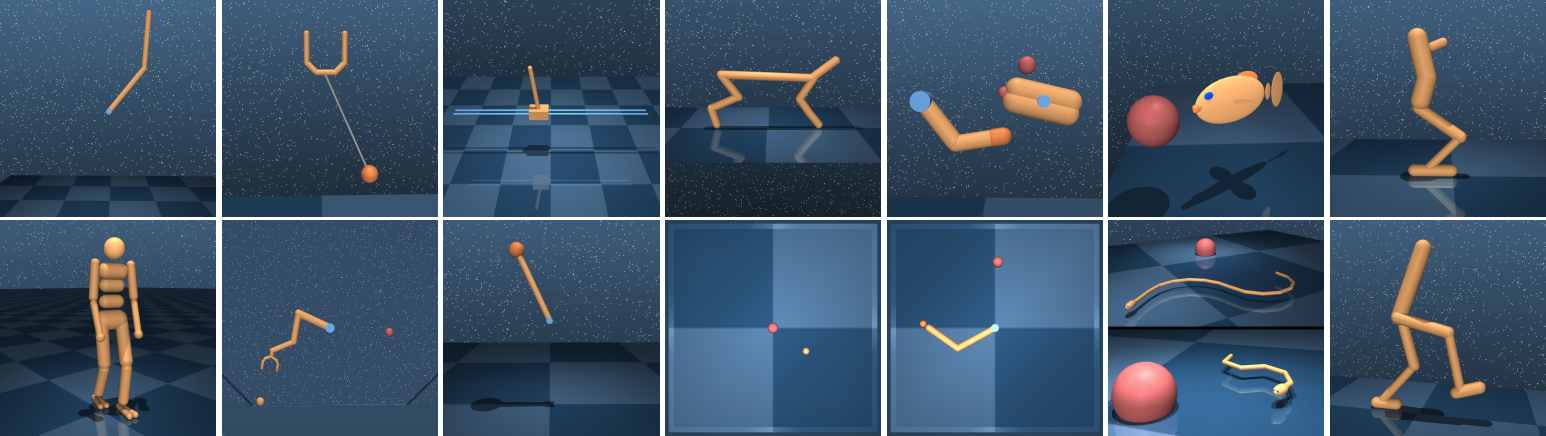}
\par\medskip
\includegraphics[width=0.83\linewidth]{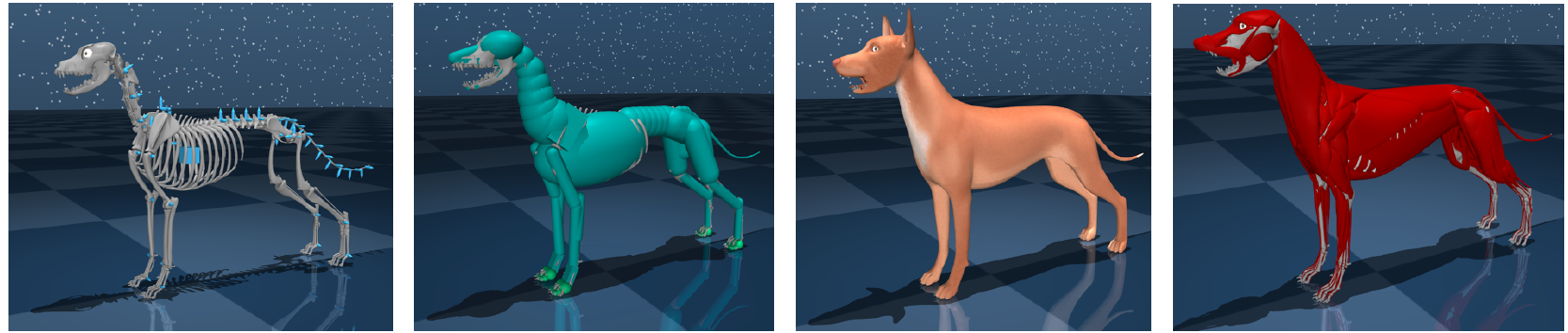}
\caption{DeepMind Control Suite examples. The panels
illustrate the suite and its bodies; the evaluated task collections are
specified in Appendix~\ref{app:dmc}.}
\label{fig:app_dmc}
\end{figure}

\subsection{HumanoidBench-Medium}
\label{app:humanoidbench}

HumanoidBench provides simulated whole-body control tasks involving
locomotion and manipulation~\citep{sferrazza2024humanoidbench}.
The full benchmark has 27 tasks and supports different robot and
end-effector configurations. Its environments combine balance,
coordinated limb motion, and interaction with obstacles or objects.
The official project also provides state, visual, and tactile observation
interfaces; these capabilities describe the full benchmark.

\begin{figure}[htbp]
\centering
\includegraphics[width=0.88\linewidth]{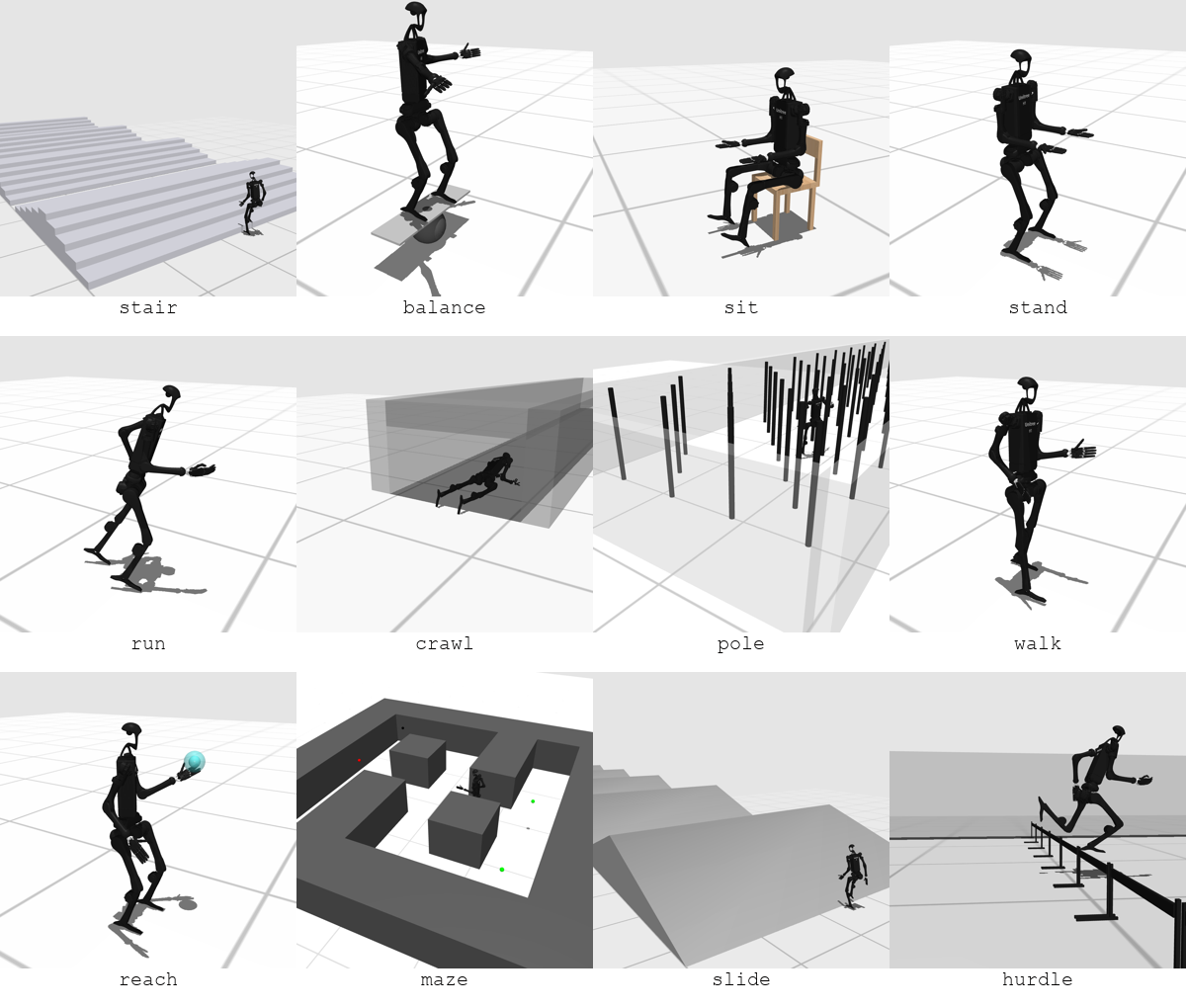}
\caption{Locomotion-related environments from the official HumanoidBench
project.}
\label{fig:app_humanoidbench}
\end{figure}

Our HB-Medium setting uses the Unitree H1 configuration
without dexterous hands and nine locomotion tasks:
\texttt{walk}, \texttt{stand}, \texttt{run}, \texttt{stair},
\texttt{crawl}, \texttt{pole}, \texttt{slide}, \texttt{hurdle},
and \texttt{maze}. The corresponding environment identifiers have the
form \texttt{h1-\{task\}-v0}. Together, these tasks cover posture control,
level-ground locomotion, and movement through structured terrain or
obstacles. We train for 1M interactions per task and report mean normalized
return. Figure~\ref{fig:app_humanoidbench} provides visual context from
the official project.

\subsection{ShadowHand}
\label{app:shadowhand}

The dexterous-manipulation suite introduced by
\citet{huang2021generalization} uses a simulated Shadow Hand to manipulate
objects with diverse geometries. The released collection contains 114
objects drawn from the YCB and ContactDB collections~\citep{calli2015benchmarking,brahmbhatt2019contactdb}. Different shapes
change the available contacts and the finger motions needed to manipulate
an object. The original work also studies generalization to held-out
objects using geometry-based representations.

\begin{figure}[htbp]
\centering
\includegraphics[width=0.53\linewidth]{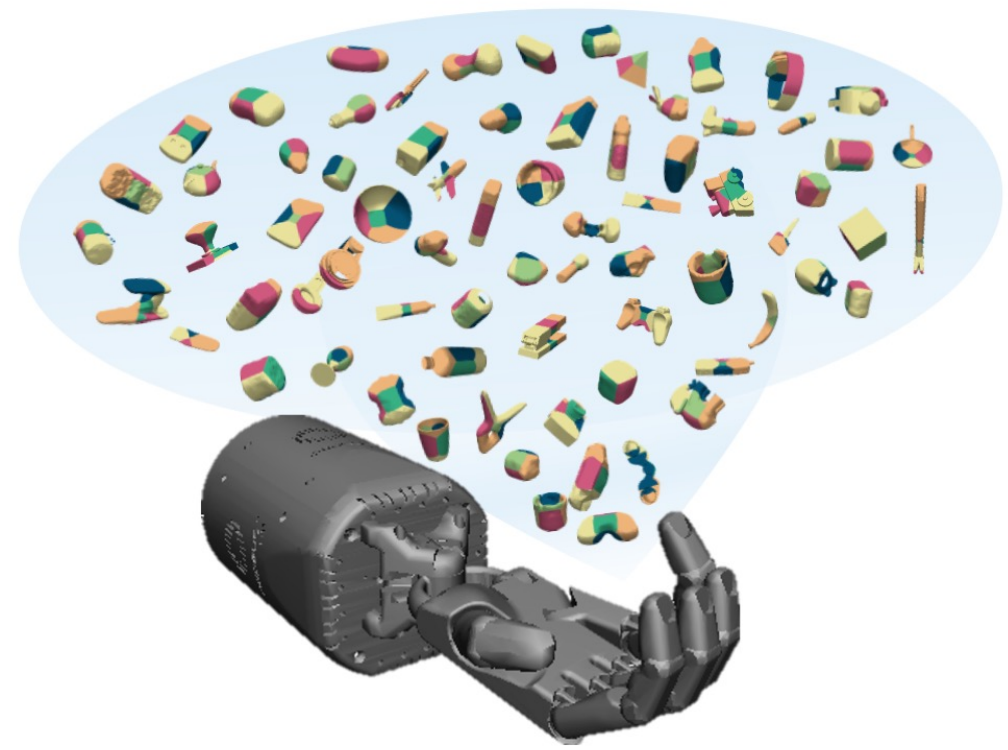}
\caption{The Shadow Hand and the object diversity of the original
manipulation suite. Our experiment uses its 85-object training subset.}
\label{fig:app_shadowhand}
\end{figure}

Our capacity-scaling experiment uses its 85 training objects, with sparse task rewards. Each object defines a
task and receives 1M training interactions. ShadowHand contributes
85 of the 165 jointly trained tasks, alongside 50 MT50 tasks and 30 DMC
tasks. We report its group-average score. Figure~\ref{fig:app_shadowhand} illustrates the suite,
and Table~\ref{tab:app_shadowhand_tasks} lists the selected objects.

\subsection{Task collections}
\label{app:task_collections}

The following tables identify the task collections used by our experiments.
Names identify tasks independently of package versions and preprocessing;
those implementation settings are recorded in
Table~\ref{tab:app_environment_config}.

\begin{table}[!htbp]
\centering
\caption{The 50 MT50 task names.}
\label{tab:app_mt50_tasks}
\small
\begin{tabularx}{\linewidth}{@{}XXX@{}}
\toprule
assembly & hand-insert & plate-slide-back-side \\
basketball & drawer-close & peg-insert-side \\
bin-picking & drawer-open & peg-unplug-side \\
box-close & faucet-open & soccer \\
button-press-topdown & faucet-close & stick-push \\
button-press-topdown-wall & hammer & stick-pull \\
button-press & handle-press-side & push \\
button-press-wall & handle-press & push-wall \\
coffee-button & handle-pull-side & push-back \\
coffee-pull & handle-pull & reach \\
coffee-push & lever-pull & reach-wall \\
dial-turn & pick-place-wall & shelf-place \\
disassemble & pick-out-of-hole & sweep-into \\
door-close & pick-place & sweep \\
door-lock & plate-slide & window-open \\
door-open & plate-slide-side & window-close \\
door-unlock & plate-slide-back &  \\
\bottomrule
\end{tabularx}
\end{table}

\begin{table}[!htbp]
\centering
\caption{The 30 DMC tasks in joint capacity scaling, grouped by domain.
Task suffixes retain the naming of the reference task collection.}
\label{tab:app_dmc30_tasks}
\small
\begin{tabularx}{\linewidth}{@{}l r X@{}}
\toprule
Domain & Count & Task suffixes \\
\midrule
Walker & 5 & stand, walk, run, walk\_backwards, run\_backwards \\
Cheetah & 5 & run, run\_backwards, run\_front, run\_back, jump \\
Reacher & 4 & easy, hard, three\_easy, three\_hard \\
Acrobot & 1 & swingup \\
Pendulum & 2 & swingup, spin \\
Cartpole & 4 & balance, balance\_sparse, swingup, swingup\_sparse \\
Ball-in-cup & 2 & catch, spin \\
Finger & 3 & spin, turn\_easy, turn\_hard \\
Fish & 1 & swim \\
Hopper & 3 & stand, hop, hop\_backwards \\
\bottomrule
\end{tabularx}
\end{table}

\begin{table}[!htbp]
\centering
\caption{The 85 ShadowHand training-object identifiers in the joint experiment.}
\label{tab:app_shadowhand_tasks}
\small
\begin{tabularx}{\linewidth}{@{}XXX@{}}
\toprule
e\_toy\_airplane & d\_toy\_airplane & d\_cups \\
knife & wood\_block & camera \\
flat\_screwdriver & small\_marker & d\_lego\_duplo \\
elephant & sugar\_box & golf\_ball \\
apple & ball & k\_toy\_airplane \\
scissors & torus & b\_cups \\
i\_cups & i\_toy\_airplane & softball \\
cup & chain & wine\_glass \\
foam\_brick & j\_cups & chips\_can \\
pudding\_box & c\_toy\_airplane & cube \\
wristwatch & airplane & master\_chef\_can \\
padlock & nine\_hole\_peg\_test & alarm\_clock \\
power\_drill & water\_bottle & gelatin\_box \\
binoculars & c\_cups & h\_lego\_duplo \\
b\_lego\_duplo & medium\_clamp & baseball \\
ps\_controller & large\_marker & light\_bulb \\
mouse & h\_cups & banana \\
hammer & b\_colored\_wood\_blocks & rubber\_duck \\
f\_lego\_duplo & j\_lego\_duplo & headphones \\
piggy\_bank & f\_toy\_airplane & i\_lego\_duplo \\
can & toothbrush & b\_toy\_airplane \\
extra\_large\_clamp & tennis\_ball & pitcher\_base \\
peach & mug & j\_toy\_airplane \\
a\_lego\_duplo & sponge & g\_lego\_duplo \\
racquetball & k\_lego\_duplo & cracker\_box \\
tuna\_fish\_can & phillips\_screwdriver & orange \\
a\_cups & f\_cups & e\_cups \\
pan & c\_lego\_duplo &  \\
strawberry & d\_marbles &  \\
\bottomrule
\end{tabularx}
\end{table}

\clearpage
\subsection{Baselines}
\label{app:baselines}

The main comparison includes nine baselines within the BRC training
pipeline. BRC-FP32 provides the high-precision reference. The remaining
methods are adapted to the FP8 persistent-state setting. The descriptions
below summarize the source methods. Shared training and evaluation
settings are given in Appendix~\ref{app:protocol}.

\paragraph{BRC-FP32.}
Bigger, Regularized, Categorical (BRC) combines high-capacity value
networks, regularization, categorical temporal-difference learning, and
learned task embeddings for online multi-task reinforcement
learning~\citep{nauman2026bigger}. Its critic uses a categorical value
representation trained with cross-entropy. BRC-FP32 supplies both the
learning framework for our precision comparisons and the high-precision
reference for evaluating performance and training costs. It also serves
as the reference in the capacity-scaling experiment.

\paragraph{Stochastic rounding (SR).}
SR rounds a value to one of its two adjacent representable numbers with
probabilities determined by their distances from that
value~\citep{croci2022stochastic}. For an in-range value on a fixed grid,
the rounded result equals the input in expectation, allowing small
updates to contribute in expectation. SR samples these
decisions separately across elements and provides the direct reference
for assessing the benefit of coordinating rounding errors.

\paragraph{FP16RL.}
FP16RL develops numerical modifications that enable soft actor--critic
training in half precision~\citep{bjorck2021low}. These include stable
reformulations of sensitive computations, loss scaling, and an Adam
update that stores the square root of the second moment. Kahan
summation compensates for lost increments in critic parameter updates,
entropy-temperature updates, and target-network averaging. The method
therefore provides a low-precision RL reference based on numerical
stabilization and explicit compensation. Its original training format
is FP16.

\paragraph{ECO.}
The Error-Compensating Optimizer (ECO) updates quantized parameters
without maintaining a separate full-precision master-weight
copy~\citep{nikdan2026eco}. It feeds the residual from parameter
quantization into the optimizer's existing momentum, so information
lost during writeback can influence later updates. The source work
develops this approach for momentum SGD and Adam. ECO represents
error compensation through optimizer dynamics, without adding a
separate parameter-sized residual buffer.

\paragraph{FlashOptim.}
FlashOptim compresses training state through weight splitting and
optimizer-state quantization~\citep{ortiz2026flashoptim}. A low-precision
weight and an integer correction term jointly represent a more precise
parameter, which is reconstructed during the optimizer update. The
correction is scaled to the local spacing of the weight representation.
The method also compresses optimizer moments to eight bits and fuses
their decoding, update, and encoding. It provides a reference that
retains update information through explicit residual storage.

\paragraph{MS-AMP O2 (FP8-LM).}
FP8-LM introduces a staged mixed-precision training framework that
extends FP8 to gradients, communication, and optimizer
state~\citep{peng2023fp8}. Its precision-decoupling strategy assigns
different formats according to the numerical sensitivity of each
component, while scaling helps manage the limited FP8 range. In the
documented MS-AMP O2 configuration, the first optimizer moment uses
FP8, the second uses FP16, and weights remain FP16. This is a reference
for selective precision allocation in the optimizer.

\paragraph{COAT.}
COAT reduces training memory through FP8 optimizer-state compression
and activation compression~\citep{xi2025coat}. For optimizer states,
dynamic range expansion applies a group-dependent nonlinear transform
before quantization to improve use of the available FP8 values. For
activations, COAT combines different quantization granularities across
linear and nonlinear operations. Its optimizer-state component provides
a reference for improving numerical representation before quantization.

\paragraph{Correlated Quantization (CQ).}
CQ was introduced for distributed mean estimation and
optimization~\citep{suresh2022correlated}. It coordinates randomness
across clients while preserving unbiased quantization, reducing the
error of the aggregate estimate when client values are similar. Its
analysis relates estimation error to the dispersion of the inputs.
CQ provides a rounding reference that uses dependence between errors
to improve their aggregate behavior.

\paragraph{Signed-SR$_\epsilon$.}
This rule biases SR toward a selected
direction~\citep{xia2022influence}. In its original
gradient-descent setting, the gradient sign determines the preferred
rounding direction, and the bias parameter controls the probability
shift, clipped to valid probabilities. The resulting bias favors the
descent direction and can help prevent stagnation. This comparator
examines deliberately biased rounding as a way to retain useful update
information.

\paragraph{Round-to-nearest (RTN) ablation reference.}
RTN selects the nearest representable value~\citep{croci2022stochastic}; an update smaller than half the local spacing in its direction can therefore round back to
the stored value. 

\subsection{Baseline Precision Configurations}
\label{app:baseline-precision}

Table~\ref{tab:app_baseline_precision} summarizes the implemented baseline
configurations.

\begin{table}[htbp]
\centering
\caption{Precision configurations of the implemented baselines.
Formats refer to the main dense weights and their optimizer states.
FP8 denotes E4M3; A, C, and T denote the actor, online critic, and target
critic. Targets store absolute parameters.}
\label{tab:app_baseline_precision}
\small
\setlength{\tabcolsep}{3pt}
\renewcommand{\arraystretch}{1.18}
\begin{tabularx}{\linewidth}{@{}
>{\hsize=1.18\hsize\linewidth=\hsize\raggedright\arraybackslash}X
>{\hsize=0.93\hsize\linewidth=\hsize\centering\arraybackslash}X
>{\hsize=1.11\hsize\linewidth=\hsize\centering\arraybackslash}X
>{\hsize=0.76\hsize\linewidth=\hsize\centering\arraybackslash}X
>{\hsize=1.02\hsize\linewidth=\hsize\raggedright\arraybackslash}X@{}}
\toprule
Method & \shortstack{Online weights\\/ rounding}
& Adam states & \shortstack{Target\\/ rounding} & Extra state \\
\midrule
BRC-FP32 & FP32 & FP32 & FP32 & None \\
Independent SR & FP8 / SR
& FP8 / SR & FP8 / SR & None \\
FP16RL & FP8 / RTN
& FP8 $(m,\sqrt{v})$ & FP8 / RTN & FP16 Kahan (A/C/T) \\
ECO & FP8 / RTN
& FP8 $(m,v)$ & FP8 / RTN & None \\
FlashOptim & FP8 / RTN
& \shortstack{$m$: INT8\\$v$: UINT8} & FP8 / RTN & INT8 weight corrections (A/C) \\
MS-AMP O2 (FP8-LM) & FP8 / RTN
& FP8 $(m,v)$ & FP8 / RTN & None \\
COAT & FP8 / RTN
& FP8 $(m,v)$, DRE & FP8 / RTN & FP32 DRE metadata \\
Correlated Quantization & FP8 / CQ
& FP8 $(m,v)$ & FP8 / RTN & None \\
Signed-SR$_\epsilon$ & FP8 / signed-SR
& FP8 $(m,v)$ & FP8 / RTN & None \\
\bottomrule
\end{tabularx}
\vspace{3pt}

\end{table}

FP16RL additionally uses FP32 temperature compensation and initial loss/target
scales of $10^4$. ECO feeds weight error into momentum before moment
quantization. FlashOptim applies softsign and square-root transforms to its
first- and second-moment codes. MS-AMP O2 uses power-of-two online-weight and
moment scales and transient FP8 gradient quantization. COAT uses dynamic range
expansion (DRE), storing an FP32 exponent and center per moment block in addition
to its scale, and quantizes residual normalization/ReLU activations in groups
of 16. CQ uses stratified sampling within $2\times2$ weight groups; signed-SR
uses the sign of the candidate weight displacement.

\subsection{Training and evaluation protocol}
\label{app:protocol}

All experiments use five random seeds. In the main comparison, methods
use matched architectures, batch sizes, and update frequencies within
each benchmark.
Evaluation uses 10 episodes per task every 25K steps. Let
$s_{j,k}$ denote the score computed from these episodes for task $k$
under training seed $j$, using success rate for MT50 and the
benchmark-specific score transformation for return-based metrics.
For a collection of $T$ tasks, aggregation is
\begin{equation}
  \bar s_j=\frac{1}{T}\sum_{k=1}^{T}s_{j,k},
  \qquad
  \widehat\mu=\frac{1}{5}\sum_{j=1}^{5}\bar s_j.
  \label{eq:app_score_aggregation}
\end{equation}
The 95\% confidence intervals are obtained by bootstrapping the five
seed-level task averages. For joint training, each benchmark group has
its own task average.

The training and evaluation settings are recorded in
Tables~\ref{tab:app_environment_config}--\ref{tab:app_statistics_config}.
The capacity experiment compares BRC-FP32 with critic width 4096 and
CoSR with critic width 8192, at approximately matched peak JAX-allocated
training memory. Each receives the same per-task interaction
budget. The memory constraint concerns peak allocated training memory.
Shared entries in these tables use one actor and one two-critic BroNet~\citep{nauman2024bigger}
with ReLU and LayerNorm~\citep{ba2016layer}. The actor is a tanh-Gaussian. Observations are
zero-padded on the right, and actions are masked to each task's own
dimension. A true terminal blocks the value bootstrap, while truncation
does not. Meta-World resamples the goal at every reset. The reward scale
uses the per-task empirical return and empirical entropy. Temperature is
optimized by Adam with $\beta_1=0.5$; its target is $-d_a/2$ on the
padded action dimension. DMC action repeats are the suite physics
substeps, and the HB repeat is the environment frame skip. Joint-165
horizons and repeats are listed in the order MT50, DMC, and ShadowHand. Joint-165 parameter counts list
the shared actor and then the critics at widths 4096 and 8192.

\begin{table}[!htbp]
\centering
\caption{Environment and data-collection settings. Joint-165 denotes
joint training on MT50, DMC-30, and ShadowHand-85.}
\label{tab:app_environment_config}
\small
\begin{tabularx}{\linewidth}{@{}p{0.38\linewidth}*{4}{>{\centering\arraybackslash}X}@{}}
\toprule
Setting & MT50 & DMC-Hard & HB-Medium & Joint-165 \\
\midrule
Number of tasks & 50 & 7 & 9 & 165 \\
Environment steps / task & 500K & 500K & 1M & 1M \\
Training seeds & 5 & 5 & 5 & 5 \\
Evaluation episodes / task & 10 & 10 & 10 & 10 \\
Evaluation interval (steps) & 25K & 25K & 25K & 25K \\
Observation fields and task encoding & 39-D; L1-32 & Suite fields; L1-32 & 51-D; L1-32 & 68-D padded; L1-32 \\
Observation and action dimensions & 39 / 4 & Dog 223/38; hum.\ 67/21 & 51 / 19 & 68 / 20 \\
Observation normalization & \multicolumn{4}{c}{Identity} \\
Action scaling / padding / masks & \multicolumn{4}{c}{$[-1,1]$, then mask} \\
Episode horizon & 200 & 1{,}000 & 1{,}000 & 200 / 1{,}000 / 100 \\
Action repeat & 1 & Dog 3, hum.\ 5 & 10 & 1 / suite / 1 \\
Termination and truncation handling & \multicolumn{4}{c}{Terminal blocks bootstrap} \\
Environments / task & \multicolumn{4}{c}{1} \\
Task sampling / replay balancing & \multicolumn{4}{c}{Uniform, synced} \\
Random exploration / warmup steps & \multicolumn{4}{c}{5{,}000} \\
Replay-buffer capacity per task & \multicolumn{4}{c}{1M} \\
Batch size & \multicolumn{4}{c}{1{,}024} \\
Updates per collection step & \multicolumn{4}{c}{2} \\
Transitions per collection step & 50 & Dog 4, hum.\ 3 & 9 & 165 \\
Training reward transformation & \multicolumn{4}{c}{Return scale, $v_{\max}=10$} \\
\bottomrule
\end{tabularx}
\end{table}

\begin{table}[!htbp]
\centering
\caption{Architecture and optimization settings. The two widths shown
for Joint-165 correspond to BRC-FP32 and CoSR, respectively.}
\label{tab:app_optimization_config}
\small
\begin{tabularx}{\linewidth}{@{}p{0.38\linewidth}*{4}{>{\centering\arraybackslash}X}@{}}
\toprule
Setting & MT50 & DMC-Hard & HB-Medium & Joint-165 \\
\midrule
Optimizer & AdamW & AdamW & AdamW & AdamW \\
Actor architecture / depth / width & \multicolumn{4}{c}{BroNet, $1\times 256$} \\
Critic architecture / depth & \multicolumn{4}{c}{BroNet, depth 2} \\
Critic width & 4096 & 4096 & 4096 & 4096 / 8192 \\
Number of critics & \multicolumn{4}{c}{2} \\
Actor / critic parameter counts & 153{,}608 / 135{,}784{,}202 & Dog 218{,}188 / 137{,}568{,}586; hum.\ 169{,}514 / 136{,}151{,}338 & 164{,}390 / 136{,}004{,}074 & 169{,}256 / 136{,}156{,}522 / 540{,}743{,}018 \\
Task-embedding dimension & \multicolumn{4}{c}{32, L1-normalized} \\
Categorical critic bins and support & \multicolumn{4}{c}{101 bins on $[-10,10]$} \\
Discount factor $\gamma$ & \multicolumn{4}{c}{0.99} \\
Actor learning rate & \multicolumn{4}{c}{$3\times 10^{-4}$} \\
Critic learning rate & \multicolumn{4}{c}{$3\times 10^{-4}$} \\
Temperature learning rate & \multicolumn{4}{c}{$3\times 10^{-4}$} \\
Adam $\beta_1$, $\beta_2$, and $\epsilon$ & \multicolumn{4}{c}{0.9, 0.999, $10^{-8}$} \\
Weight decay $\lambda$ & \multicolumn{4}{c}{$10^{-4}$} \\
Learning-rate schedule & \multicolumn{4}{c}{Constant} \\
Actor update frequency & \multicolumn{4}{c}{Every critic update} \\
Target update frequency & \multicolumn{4}{c}{Every critic update} \\
Target smoothing coefficient $\tau$ & \multicolumn{4}{c}{0.005} \\
Entropy target and initial temperature & \multicolumn{4}{c}{$-d_a/2$; $0.1$} \\
Gradient clipping and other regularizers & \multicolumn{4}{c}{None} \\
\bottomrule
\end{tabularx}
\end{table}

\begin{table}[!htbp]
\centering
\caption{Precision and storage specification for CoSR. The format of
persistent state is distinguished from computation and accumulation precision.}
\label{tab:app_precision_config}
\small
\begin{tabularx}{\linewidth}{@{}p{0.40\linewidth}>{\raggedright\arraybackslash}X@{}}
\toprule
Component & Setting \\
\midrule
Main actor and critic weight matrices & FP8 codes, separate scales \\
Main Adam first- and second-moment states & FP8 codes; one scale per moment \\
Target representation & FP8 lag relative to the online critic \\
Dense compensation for these states & None \\
Weight FP8 encoding variant & E4M3 residuals; one FP32 scale per matrix; CoSR on non-overlapping $2\times 2$ blocks. Input, policy-head, and 101-bin kernels are BF16 \\
First- and second-moment FP8 variants & Actor and critic residual moments: E4M3, separate block-128 FP32 scales. CoSR couples adjacent coordinates and complements $m$ and $v$ \\
Target-lag FP8 variant and rounding rule & E4M3, one FP32 scale per matrix, round-to-nearest. Target $=$ online weight $+$ dequantized lag \\
Scale dtype, granularity, and update rule & FP32. Weight and lag: $\mathrm{amax}/448$. Moments: block-128 amax. Backward: delayed amax history of length 1{,}024 \\
Clipping, saturation, and subnormal handling & E4M3 range $\pm 448$. Zero amax uses scale 1. Subnormal moment scales round up to the next normal \\
Biases, normalization parameters, and embeddings & FP32 \\
Temperature and other scalar states & FP32 \\
Forward / backward operand precision & Forward activations and residual weights: E4M3. Backward output gradients: E5M2 \\
Rounding random-number construction & \texttt{PRNGKey(seed)}, update step, and path CRC32. Not stored \\
\bottomrule
\end{tabularx}
\end{table}

\begin{table}[!htbp]
\centering
\caption{Evaluation and measurement details shared by the reported
comparisons, with benchmark-specific entries where applicable.}
\label{tab:app_statistics_config}
\small
\begin{tabularx}{\linewidth}{@{}p{0.40\linewidth}>{\raggedright\arraybackslash}X@{}}
\toprule
Item & Setting \\
\midrule
GPU model & RTX PRO 6000 Blackwell \\
Number of GPUs per run & 1 \\
CPU and host memory & 2$\times$ Xeon Platinum 8457C; 503\,GiB \\
Driver, CUDA, JAX, and compiler versions & 580.95.05; CUDA 12.8; JAX 0.6.0; XLA autotune 0 \\
Training and evaluation seed identifiers & 1, 2, 3, 42, 123 \\
Evaluation action selection & $\tanh(\mathrm{mean})$, temperature 0 \\
Final checkpoint or averaging window & Last evaluation \\
DMC return-normalization rule & Return$/1{,}000$ \\
HB return-normalization rule and reference scores & $(R-R_{\mathrm{rand}})/(R_{\star}-R_{\mathrm{rand}})$. $R_{\star}/R_{\mathrm{rand}}$ in Appendix~\ref{app:humanoidbench} order: 700/2.377, 800/10.545, 700/2.02, 700/3.112, 700/272.658, 700/20.09, 700/3.191, 700/2.214, 1{,}200/106.441 \\
ShadowHand group-score definition & Mean success, 85 objects \\
Task weighting & Equal within each group \\
Uncertainty unit & Seed-level task average \\
Confidence level & 95\% \\
Bootstrap method and resample count & Percentile, 50{,}000 \\
Persistent-state accounting & Weights, moments, targets, scales, compensation \\
Peak-memory accounting & Training state and temporaries \\
Replay-buffer location and memory inclusion & CPU NumPy; excluded from GPU totals \\
Device-memory measurement API and units & NVML, 20\,ms; GiB $=$ bytes$/1024^3$; JAX peak separate \\
Update timing & After warmup; excludes compile, interaction, evaluation \\
Warmup and timed-update counts & 100 calls in 6{,}000--6{,}099, 12{,}000--12{,}099, 19{,}901--20{,}000; 10 warmups each \\
Latency statistic and repetition count & Mean, median, P95; 300 calls, divided by 2 \\
\bottomrule
\end{tabularx}
\end{table}

\clearpage

\section{Proofs of the theoretical results}
\label{app:cosr_proofs}

\subsection{Conditional rounding model and an extremal-coupling lemma}
\label{app:cosr_prelim}

All expectations in the rounding proofs are conditional on the current
candidates, quantization grids (including their scales), and recorded
operands or sensitivity coefficients. These quantities are fixed before
fresh rounding randomness is generated. We use the ideal scalar SR model
on finite bracketing grid points; candidates are within the representable
range, so no additional clipping changes their SR marginals. The grid
spacing need not be uniform or shared across coordinates.

For a scalar candidate $z_i$ bracketed by $\ell_i$ and $\ell_i+h_i$, write
\begin{equation}
  z_i=\ell_i+h_i p_i,\qquad
  \widehat z_i=\ell_i+h_i B_i,\qquad
  B_i\sim\operatorname{Bernoulli}(p_i).
  \label{eq:app_sr_model}
\end{equation}
Here $h_i>0$ and $p_i\in[0,1]$. Exactly representable candidates are rounded
deterministically and have zero error; they can also be treated as
degenerate coordinates with $h_i=0$ and $p_i=0$.
For $e_i=\widehat z_i-z_i=h_i(B_i-p_i)$,
\begin{equation}
  \mathbb E[e_i]=0,\qquad
  \nu_i:=\mathbb E[e_i^2]=h_i^2p_i(1-p_i),\qquad
  \operatorname{Cov}(e_i,e_j)
    =h_i h_j\operatorname{Cov}(B_i,B_j).
  \label{eq:app_sr_moments}
\end{equation}
Thus fixing the scalar SR marginals fixes all diagonal second moments,
regardless of dependence between coordinates. In particular,
$\mathbb E\|e\|_2^2=\sum_i\nu_i$ is unchanged by the coupling.

\paragraph{Lemma: extremal scalar coupling.}
Let $B_1\sim\operatorname{Bernoulli}(p)$ and
$B_2\sim\operatorname{Bernoulli}(q)$. Every coupling of these marginals
satisfies
\begin{equation}
 \kappa_-(p,q)
 \le \operatorname{Cov}(B_1,B_2)
 \le \kappa_+(p,q),
 \label{eq:app_cov_bounds}
\end{equation}
where
\begin{equation}
 \begin{aligned}
  \kappa_-(p,q)&=\max(0,p+q-1)-pq\le0,\\
  \kappa_+(p,q)&=\min(p,q)-pq\ge0.
 \end{aligned}
 \label{eq:app_kappa}
\end{equation}
For $U\sim\mathcal U(0,1)$, the common-uniform construction
\begin{equation}
 B_1=\mathbf1[U<p],\qquad B_2=\mathbf1[U<q]
 \label{eq:app_common}
\end{equation}
attains $\kappa_+$, and the complementary-uniform construction
\begin{equation}
 B_1=\mathbf1[U<p],\qquad B_2=\mathbf1[1-U<q]
 \label{eq:app_complement}
\end{equation}
attains $\kappa_-$. Both constructions preserve the scalar marginals.

\paragraph{Proof.}
Set $q_{11}=\Pr(B_1=1,B_2=1)$. Nonnegativity of the four joint
probabilities gives
\begin{equation}
 q_{11}\ge0,\quad p-q_{11}\ge0,\quad q-q_{11}\ge0,
 \quad 1-p-q+q_{11}\ge0.
\end{equation}
Consequently,
$\max(0,p+q-1)\le q_{11}\le\min(p,q)$.
Since $\operatorname{Cov}(B_1,B_2)=q_{11}-pq$, this proves the bounds.
In the common-uniform construction, the two upward-rounding events
intersect on an interval of length $\min(p,q)$.
In the complementary construction, their intersection is
$\{1-q<U<p\}$, of length $\max(0,p+q-1)$.
Finally, $U$ and $1-U$ are both uniform, so each marginal is unchanged.
\hfill$\square$

A consequence used below is that, for fixed scalar SR marginals and
fixed coefficients $a,b$,
\begin{equation}
 \mathbb E(ae_1+be_2)^2
 =a^2\nu_1+b^2\nu_2
    +2ab\operatorname{Cov}(e_1,e_2).
 \label{eq:app_scalar_objective}
\end{equation}
Its minimum is attained by complementary uniforms when $ab>0$, and by
common uniforms when $ab<0$. If $ab=0$, the coupling does not affect
the objective. This is a minimum over all couplings of the fixed scalar
marginals, not merely over the two displayed constructions.

\subsection{Proof of Proposition 1: bidirectionally optimal weight coupling}
\label{app:cosr_weight}

Use zero-based indices. Fix the recorded forward input
$X\in\mathbb R^{B\times d_{\mathrm{in}}}$, output cotangent
$G\in\mathbb R^{B\times d_{\mathrm{out}}}$, candidate weights
$Z\in\mathbb R^{d_{\mathrm{in}}\times d_{\mathrm{out}}}$, and all scalar
quantization grids, where $B$ is the batch size. Let $\widehat W$ be the
weights after writeback and $E=\widehat W-Z$ their rounding error.
The forward and backward-input risks are
\begin{equation}
 \mathcal R_f(P)=\mathbb E_P\|XE\|_F^2,\qquad
 \mathcal R_b(P)=\mathbb E_P\|GE^\top\|_F^2,
 \label{eq:app_weight_risks}
\end{equation}
where $P$ is the joint rounding distribution and $\|\cdot\|_F$ is the
Frobenius norm. Let $h_{ij}$ and $p_{ij}$ be the grid width and
upward-rounding probability at the global matrix coordinate $(i,j)$, and
write
\begin{equation}
 \nu_{ij}=h_{ij}^2p_{ij}(1-p_{ij}).
 \label{eq:app_nu_matrix}
\end{equation}

Pair adjacent rows and columns to form the fixed partition
\begin{equation}
 \begin{aligned}
 \mathcal I_r&=\{2r,2r+1\}\cap\{0,\ldots,d_{\mathrm{in}}-1\},\\
 \mathcal J_c&=\{2c,2c+1\}\cap\{0,\ldots,d_{\mathrm{out}}-1\},\\
 \mathcal B_{rc}&=\mathcal I_r\times\mathcal J_c,
 \end{aligned}
 \label{eq:app_block_partition}
\end{equation}
with $0\le r<\lceil d_{\mathrm{in}}/2\rceil$ and
$0\le c<\lceil d_{\mathrm{out}}/2\rceil$.
When both dimensions are even, all blocks are the complete $2\times2$
blocks used in the main-text construction. For an odd dimension, the
partition also contains $2\times1$, $1\times2$, or $1\times1$ boundary
blocks. We specify their rounding below to extend the proof to these cases.
Let $\mathcal P_2$ contain all distributions that preserve the scalar SR
marginals and are independent across the blocks of this partition.
Dependence within a block is otherwise unrestricted.

\paragraph{Step 1: isolate the coupling-dependent terms.}
Define $K_X=X^\top X$ and $K_G=G^\top G$. Expanding the forward risk
under an arbitrary $P\in\mathcal P_2$ gives
\begin{align}
 \mathcal R_f(P)
 &=\sum_{j=0}^{d_{\mathrm{out}}-1}
   \sum_{i,k=0}^{d_{\mathrm{in}}-1}
    (K_X)_{ik}\,\mathbb E_P[E_{ij}E_{kj}] \notag\\
 &=D_f+2\sum_{r=0}^{\lfloor d_{\mathrm{in}}/2\rfloor-1}
   \sum_{j=0}^{d_{\mathrm{out}}-1}
    a_r\operatorname{Cov}_P(E_{2r,j},E_{2r+1,j}),
 \label{eq:app_forward_decomp}
\end{align}
where
\begin{equation}
 D_f=\sum_{i,j}(K_X)_{ii}\nu_{ij},\qquad
 a_r=(K_X)_{2r,2r+1}
     =\langle X_{:,2r},X_{:,2r+1}\rangle.
\end{equation}
The term $D_f$ is fixed by the scalar marginals. For a fixed column,
distinct rows that are not in the same row pair belong to different
blocks; their errors are independent and zero-mean, so their cross term
vanishes. Only the vertical within-block pairs remain.

Likewise,
\begin{align}
 \mathcal R_b(P)
 &=\sum_{i=0}^{d_{\mathrm{in}}-1}
   \sum_{j,k=0}^{d_{\mathrm{out}}-1}
    (K_G)_{jk}\,\mathbb E_P[E_{ij}E_{ik}] \notag\\
 &=D_b+2\sum_{i=0}^{d_{\mathrm{in}}-1}
   \sum_{c=0}^{\lfloor d_{\mathrm{out}}/2\rfloor-1}
    b_c\operatorname{Cov}_P(E_{i,2c},E_{i,2c+1}),
 \label{eq:app_backward_decomp}
\end{align}
where
\begin{equation}
 D_b=\sum_{i,j}(K_G)_{jj}\nu_{ij},\qquad
 b_c=(K_G)_{2c,2c+1}
     =\langle G_{:,2c},G_{:,2c+1}\rangle.
\end{equation}
The sums in $D_f,D_b$ run over all matrix coordinates; sums over
nonexistent row or column pairs are empty. Only the horizontal
within-block pairs remain in the backward risk. Covariances between
positions on a block diagonal occur in neither decomposition, because
such positions share neither a row nor a column.

\paragraph{Step 2: lower-bound every relevant pairwise contribution.}
For compactness, define
\begin{equation}
 \kappa^{[a]}(p,q)=
 \begin{cases}
  \kappa_-(p,q),&a\ge0,\\
  \kappa_+(p,q),&a<0.
 \end{cases}
 \label{eq:app_signed_kappa}
\end{equation}
For any two coordinates with errors $e_i,e_j$, the coupling lemma yields
\begin{equation}
 a\operatorname{Cov}_P(e_i,e_j)
 \ge a h_i h_j\kappa^{[a]}(p_i,p_j).
 \label{eq:app_weighted_cov_bound}
\end{equation}
For $a>0$ this uses the lower covariance bound; for $a<0$ it uses the
upper bound and reverses the inequality upon multiplication. For $a=0$
both sides are zero. Applying this bound with the same summation ranges
as in \eqref{eq:app_forward_decomp} and \eqref{eq:app_backward_decomp}
yields, for every $P\in\mathcal P_2$,
\begin{align}
 \mathcal R_f(P)&\ge
 D_f+2\sum_{r,j}a_r h_{2r,j}h_{2r+1,j}
 \kappa^{[a_r]}(p_{2r,j},p_{2r+1,j})=:L_f,
 \label{eq:app_forward_lower}\\
 \mathcal R_b(P)&\ge
 D_b+2\sum_{i,c}b_c h_{i,2c}h_{i,2c+1}
 \kappa^{[b_c]}(p_{i,2c},p_{i,2c+1})=:L_b.
 \label{eq:app_backward_lower}
\end{align}
It remains to show that a single feasible joint distribution attains
both bounds. Pairwise extrema need not be jointly compatible in a
general coupling problem; the CoSR construction supplies the required
compatibility here.

\paragraph{Step 3: the XOR construction attains all required extrema.}
In each block draw an independent $U_{rc}\sim\mathcal U(0,1)$.
For complete row and column pairs use the main-text flip flags; for a
singleton boundary row or column set the corresponding flag to zero:
\begin{equation}
 \begin{aligned}
 f_r&=\begin{cases}
 \mathbf1[a_r\ge0],&2r+1<d_{\mathrm{in}},\\
 0,&\text{otherwise},
 \end{cases}\\
 k_c&=\begin{cases}
 \mathbf1[b_c\ge0],&2c+1<d_{\mathrm{out}},\\
 0,&\text{otherwise}.
 \end{cases}
 \end{aligned}
 \label{eq:app_boundary_flags}
\end{equation}
For local indices $i,j\in\{0,1\}$ with
$(2r+i,2c+j)\in\mathcal B_{rc}$, define
\begin{equation}
 \phi_{ij}^{(r,c)}=(if_r)\oplus(jk_c),
\end{equation}
where $\oplus$ denotes exclusive OR on bits, and assign
\begin{equation}
 V_{2r+i,2c+j}=
 \begin{cases}
  U_{rc},&\phi_{ij}^{(r,c)}=0,\\
  1-U_{rc},&\phi_{ij}^{(r,c)}=1.
 \end{cases}
 \label{eq:app_xor_uniform}
\end{equation}
The upward-rounding indicator at each global coordinate is
\begin{equation}
 B_{2r+i,2c+j}
 =\mathbf1\!\left[V_{2r+i,2c+j}<p_{2r+i,2c+j}\right].
 \label{eq:app_weight_indicator}
\end{equation}
All assigned uniforms have the $\mathcal U(0,1)$ marginal, so each
coordinate retains its prescribed scalar SR distribution. The independent
draws $U_{rc}$ also give independence across blocks. Thus the resulting
distribution $P^\star$ belongs to $\mathcal P_2$.

Whenever a block contains two rows, each column present in that block
satisfies
\begin{equation}
 \phi_{0j}^{(r,c)}\oplus\phi_{1j}^{(r,c)}=f_r.
\end{equation}
Hence vertical pairs use complementary uniforms if $a_r\ge0$ and common
uniforms if $a_r<0$. The coupling lemma shows that every term in
\eqref{eq:app_forward_lower} attains equality. Similarly, whenever a
block contains two columns, each row present satisfies
\begin{equation}
 \phi_{i0}^{(r,c)}\oplus\phi_{i1}^{(r,c)}=k_c,
\end{equation}
so every horizontal pair attains equality in
\eqref{eq:app_backward_lower}. In a complete $2\times2$ block, these
choices coexist because the two vertical edges share $f_r$ and the two
horizontal edges share $k_c$; the same XOR assignment satisfies all four
edges. A $2\times1$ or $1\times2$ boundary block has a single relevant
edge, which is optimized by its row or column flag. A $1\times1$ block
uses scalar SR and contributes only fixed diagonal terms.
Consequently,
\begin{equation}
 \boxed{
 \mathcal R_f(P^\star)=L_f=\min_{P\in\mathcal P_2}\mathcal R_f(P),
 \qquad
 \mathcal R_b(P^\star)=L_b=\min_{P\in\mathcal P_2}\mathcal R_b(P).
 }
 \label{eq:app_weight_optimality}
\end{equation}
This proves Proposition 1 for complete blocks and the stated boundary
extension.\hfill$\square$

\paragraph{Comparison with independent SR.}
Under independent SR, all off-diagonal error covariances vanish, so
$\mathcal R_f(P_{\mathrm{ind}})=D_f$ and
$\mathcal R_b(P_{\mathrm{ind}})=D_b$.
Every correction term in $L_f-D_f$ and $L_b-D_b$ is nonpositive.
The claimed inequalities against independent SR follow immediately.
A given risk is strictly reduced whenever it contains a pair with a
nonzero channel inner product, positive grid widths, and both upward
probabilities strictly between zero and one. Otherwise some or all
pairwise gains may be zero. This comparison concerns the fixed recorded
operands and the specified coupling class.

\begingroup

\paragraph{Arbitrary channel pairings.}
Proposition~1 extends to any input- and output-channel pairings fixed
before the rounding randomness is drawn. Relabeling the paired channels
makes them adjacent while preserving both Frobenius-norm risks.
Applying the preceding proof with the actual channel inner products
therefore gives simultaneous forward and backward optimality over all
joint laws that preserve the scalar SR marginals and are independent
across the induced blocks. Singleton boundary channels are handled
as above.

\paragraph{Extension to larger blocks.}
Partition the input and output channels into fixed, disjoint groups
$\mathcal I_r$ and $\mathcal J_c$ of size at most $k$.
Assign row and column flip labels $s_i,t_j\in\{0,1\}$, fixed before
drawing independent $U_{rc}\sim\mathcal U(0,1)$ for each block
$\mathcal I_r\times\mathcal J_c$. For $(i,j)$ in this block, define
\begin{equation}
\begin{aligned}
V_{ij}
&=
\begin{cases}
U_{rc},   & s_i\oplus t_j=0,\\
1-U_{rc}, & s_i\oplus t_j=1,
\end{cases}
&
B_{ij}&=\mathbf 1[V_{ij}<p_{ij}].
\end{aligned}
\label{eq:app_general_block_xor}
\end{equation}
Both choices of $V_{ij}$ are uniform, so every coordinate retains
its prescribed SR marginal.

To establish the optimization property, write
$\kappa_0=\kappa_+$ and $\kappa_1=\kappa_-$.
The scalar coupling lemma gives, for distinct rows or columns
within the same block,
\begin{equation}
\begin{aligned}
\operatorname{Cov}(E_{ij},E_{i'j})
&=h_{ij}h_{i'j}
  \kappa_{s_i\oplus s_{i'}}(p_{ij},p_{i'j}),\\
\operatorname{Cov}(E_{ij},E_{ij'})
&=h_{ij}h_{ij'}
  \kappa_{t_j\oplus t_{j'}}(p_{ij},p_{ij'}).
\end{aligned}
\label{eq:app_general_block_covariance}
\end{equation}
The column flip cancels in each same-column pair, and the row flip
cancels in each same-row pair. Cross-block covariances vanish.
Consequently, the risk expansions above take the form
\begin{equation}
\mathcal R_f(P_{s,t})=D_f+F(s),
\qquad
\mathcal R_b(P_{s,t})=D_b+H(t),
\label{eq:app_general_block_separation}
\end{equation}
where $F$ and $H$ collect the corresponding covariance terms.
Thus, independently choosing
$s^\star\in\arg\min_s F(s)$ and
$t^\star\in\arg\min_t H(t)$ simultaneously minimizes both risks
within this shared-uniform XOR construction family.

The forward objective separates over row groups, and the backward
objective over column groups. Complementing all labels within a group
leaves its pairwise parities unchanged. Fixing one label therefore
reduces enumeration to $2^{k-1}$ patterns for a group of $k$ channels.
For $k=2$, the optimal choices reduce to the original two
inner-product sign checks. Larger blocks retain one uniform draw per
block but require optimizing multiple channel-pair contributions.

\par
\endgroup

\subsection{Proof of Proposition 2: update-aware coupling of Adam moments}
\label{app:cosr_adam}

Fix one coordinate of the candidate first and second moments $M,V$,
with $V>0$, at update $t+1$. For the moment decay rates
$\beta_1,\beta_2\in[0,1)$ and $t\ge0$, abbreviate the main-text
bias-correction factors as
\begin{equation}
 \begin{aligned}
 c_1&:=c_{1,t+1}=1-\beta_1^{t+1}>0,\\
 c_2&:=c_{2,t+1}=1-\beta_2^{t+1}>0.
 \end{aligned}
\end{equation}
The bias-corrected update direction in the main text is
\begin{equation}
 F(M,V)=\frac{M/c_1}{\sqrt{V/c_2}+\epsilon},\qquad \epsilon>0.
 \label{eq:app_adam_direction}
\end{equation}
Writing $\rho=\sqrt{V/c_2}$, its derivatives are
\begin{equation}
 \alpha=\frac{\partial F}{\partial M}
        =\frac{1}{c_1(\rho+\epsilon)}>0,
 \qquad
 \beta=\frac{\partial F}{\partial V}
       =-\frac{M}{2c_1c_2\rho(\rho+\epsilon)^2}.
 \label{eq:app_adam_derivatives}
\end{equation}
Thus $\operatorname{sign}(\beta)=-\operatorname{sign}(M)$.
Keeping the bias corrections explicitly shows that they do not change
the sign rule used by CoSR.

Let $h_m,h_v$ and $p_m,p_v$ denote the respective grid widths and
upward probabilities. Under any coupling of the fixed SR marginals,
\begin{equation}
 e_m=h_m(B_m-p_m),\qquad e_v=h_v(B_v-p_v).
\end{equation}
The linearized direction error is
\begin{equation}
 \delta u_{\mathrm{lin}}=\alpha e_m+\beta e_v.
\end{equation}
Its objective decomposes as
\begin{align}
 J(P)&:=\mathbb E_P(\delta u_{\mathrm{lin}})^2\notag\\
 &=\alpha^2h_m^2p_m(1-p_m)
   +\beta^2h_v^2p_v(1-p_v)
   +2\alpha\beta h_mh_v\operatorname{Cov}_P(B_m,B_v).
 \label{eq:app_adam_objective}
\end{align}
Only the final covariance term depends on the coupling.

If $M>0$, then $\alpha\beta<0$, so minimizing $J$ requires the largest
possible covariance, namely $\kappa_+(p_m,p_v)$. This is attained by
$U_v=U_m$. If $M<0$, then $\alpha\beta>0$, so minimizing $J$ requires
$\kappa_-(p_m,p_v)$, attained by $U_v=1-U_m$. If $M=0$, then $\beta=0$
and every coupling has the same linearized objective; choosing
$U_v=U_m$ is therefore also optimal. These cases give exactly the rule
\begin{equation}
 \boxed{
 U_v=\begin{cases}
 U_m,&M\ge0,\\
 1-U_m,&M<0.
 \end{cases}}
 \label{eq:app_adam_rule}
\end{equation}
By the extremal-coupling lemma, this rule minimizes $J$ over all joint
laws of $(B_m,B_v)$ with the prescribed marginals. In particular,
\begin{equation}
 \boxed{
 \mathbb E(\delta u_{\mathrm{CoSR,lin}})^2
 \le \mathbb E(\delta u_{\mathrm{SR,lin}})^2.}
 \label{eq:app_adam_guarantee}
\end{equation}
This proves Proposition 2.\hfill$\square$

\paragraph{Spatial coupling and scope of the result.}
The argument requires each $U_m$ to be marginally uniform, not independent
of uniforms assigned to other coordinates. The spatial XOR construction
preserves this marginal and can therefore coexist with the optimal
same-coordinate $m/v$ rule. Moreover, the squared Euclidean norm of the
linearized update error is the sum of its coordinatewise squares, so
summing the coordinatewise inequalities preserves the comparison.
This does not establish an optimum for additional cross-coordinate
operator-weighted objectives or for the exact nonlinear Adam ratio.

The linearization is defined at $V>0$. At $V=0$, zero is represented
exactly and $e_v=0$, so there is no nontrivial second-moment rounding to
couple; the remaining perturbation is determined by the first-moment
marginal. No derivative of $\sqrt V$ at zero is used.
Finally, as specified in the main text, the current parameter update is
computed before the new moments are quantized. The proposition describes
the reconstruction error of stored moment states under the direction
map $F$, not a change to the already-computed current update.

\subsection{Equivalence of the relative LAG recurrence and target soft updates}
\label{app:cosr_lag}

Let $\theta_t$ and $\theta_{t+1}$ be the actual online parameters before
and after weight writeback. Let $\widehat L_t$ be the decoded stored lag,
so the current reconstructed target is
\begin{equation}
 \widehat{\bar\theta}_t=\theta_t+\widehat L_t.
 \label{eq:app_lag_reconstruction}
\end{equation}
Define the actual online displacement
\begin{equation}
 \Delta\theta_t=\theta_{t+1}-\theta_t.
 \label{eq:app_actual_displacement}
\end{equation}
Consider the ordinary soft update applied to the currently represented
target:
\begin{equation}
 \bar\theta_{t+1}^{+}
 =(1-\tau)\widehat{\bar\theta}_t+\tau\theta_{t+1},
 \qquad 0<\tau\le1.
 \label{eq:app_soft_candidate}
\end{equation}
Its lag relative to the new online parameters is
\begin{align}
 L_{t+1}^{+}
 &=\bar\theta_{t+1}^{+}-\theta_{t+1}\notag\\
 &=(1-\tau)(\theta_t+\widehat L_t)
       +\tau\theta_{t+1}-\theta_{t+1}\notag\\
 &=(1-\tau)\bigl(\widehat L_t-(\theta_{t+1}-\theta_t)\bigr)\notag\\
 &=\boxed{(1-\tau)(\widehat L_t-\Delta\theta_t).}
 \label{eq:app_lag_candidate}
\end{align}
Thus, before lag quantization, the relative-state update is algebraically
identical to the original soft update.

Let $Q_L$ denote quantization to the lag's scale-defined FP8 grid followed
by decoding to parameter units. Define the lag writeback error by
\begin{equation}
 \widehat L_{t+1}=Q_L(L_{t+1}^{+}),\qquad
 \varepsilon_{t+1}^{L}=\widehat L_{t+1}-L_{t+1}^{+}.
 \label{eq:app_lag_error}
\end{equation}
The new target reconstructed from the actual online parameters satisfies
\begin{align}
 \widehat{\bar\theta}_{t+1}
 &=\theta_{t+1}+\widehat L_{t+1}\notag\\
 &=\theta_{t+1}
   +(1-\tau)(\widehat L_t-\Delta\theta_t)
   +\varepsilon_{t+1}^{L}\notag\\
 &=\boxed{(1-\tau)\widehat{\bar\theta}_t
        +\tau\theta_{t+1}+\varepsilon_{t+1}^{L}.}
 \label{eq:app_lag_identity}
\end{align}
This is the reconstructed-target identity stated in the main text.
The equality holds for each realized update; it does not require the
lag quantizer to be unbiased.\hfill$\square$

\paragraph{Consequences.}
If the two networks share their initial parameters, then
$\widehat L_0=0$ gives $\widehat{\bar\theta}_0=\theta_0$.
For comparison, define an exact EMA along the same realized online
sequence by
\begin{equation}
 \bar\theta_{t+1}^{\star}
 =(1-\tau)\bar\theta_t^{\star}+\tau\theta_{t+1},
 \qquad \bar\theta_0^{\star}=\theta_0.
\end{equation}
Subtracting it from \eqref{eq:app_lag_identity} yields, with
$d_t=\widehat{\bar\theta}_t-\bar\theta_t^{\star}$,
\begin{equation}
 d_{t+1}=(1-\tau)d_t+\varepsilon_{t+1}^{L},\qquad
 d_t=\sum_{k=1}^{t}(1-\tau)^{t-k}\varepsilon_k^{L}.
 \label{eq:app_lag_error_propagation}
\end{equation}
In particular, if lag writeback is exact, the reconstructed target equals
the original EMA at every step. With fixed online parameters,
$\Delta\theta_t=0$, and the unquantized lag candidate contracts as
$L_{t+1}^{+}=(1-\tau)\widehat L_t$.
These are algebraic properties of the relative representation; they do
not assert that the actual quantized lag is error-free or necessarily
more accurate than every absolute-target codec.

\paragraph{Why the actual online displacement is required.}
Suppose one instead used an intended displacement $\Delta\theta_t^{\rm int}$
but reconstructed the target around the actual $\theta_{t+1}$.
The resulting identity would contain an additional reference-mismatch term:
\begin{equation}
 \widehat{\bar\theta}_{t+1}
 =(1-\tau)\widehat{\bar\theta}_t+\tau\theta_{t+1}
 +(1-\tau)(\Delta\theta_t-\Delta\theta_t^{\rm int})
 +\varepsilon_{t+1}^{L}.
 \label{eq:app_lag_reference_mismatch}
\end{equation}
Using \eqref{eq:app_actual_displacement} removes this extra term and
leaves only the explicitly defined lag quantization error.

\begingroup

\paragraph{Conditional accuracy advantage of LAG.}
Consider the same soft-update candidate
$y=\bar\theta_{t+1}^{+}$ and its lag
$\ell=L_{t+1}^{+}=y-\theta_{t+1}$.
Direct storage quantizes $y$, whereas LAG quantizes $\ell$ and
reconstructs the target around $\theta_{t+1}$.
Both use RTN in the same FP8 format, with their respective
maximum-based scales.

Let $q_{\max}$ be the largest finite magnitude in the unscaled
FP8 grid and $\delta_{\max}$ its largest adjacent-point spacing.
For a nonzero tensor $x$, use
$s_x=\|x\|_\infty/q_{\max}$ and let $Q(x)$ denote quantization
followed by decoding. Assuming no overflow and ignoring rounding
in FP32 arithmetic, the half-gap bound gives
\begin{equation}
\|Q(x)-x\|_\infty
\le \frac{s_x\delta_{\max}}{2}
= c_{\mathrm{FP8}}\|x\|_\infty,
\qquad
c_{\mathrm{FP8}}
=\frac{\delta_{\max}}{2q_{\max}}.
\label{eq:app_lag_max_scale_bound}
\end{equation}
The zero tensor is represented exactly.
The constant $c_{\mathrm{FP8}}$ depends only on the format.

The respective target writeback errors are
$e_{\mathrm{LAG}}=Q(\ell)-\ell$ and
$e_{\mathrm{direct}}=Q(y)-y$, hence
\begin{equation}
\begin{aligned}
\|e_{\mathrm{LAG}}\|_\infty
&\le c_{\mathrm{FP8}}\|\ell\|_\infty,\\
\|e_{\mathrm{direct}}\|_\infty
&\le c_{\mathrm{FP8}}\|y\|_\infty.
\end{aligned}
\label{eq:app_lag_direct_error_bounds}
\end{equation}
If the target and online parameters are sufficiently close that
\begin{equation}
\|\ell\|_\infty\le\rho\|y\|_\infty,
\qquad 0\le\rho<1,
\label{eq:app_lag_relative_range_condition}
\end{equation}
then LAG's error bound is at most $\rho$ times the corresponding
bound for direct storage. This conditional accuracy advantage
comes from matching the quantization scale to the smaller
range of differences.

\paragraph{Long-term target tracking.}
With $d_0=0$, the error recurrence established above implies that
a uniform bound
$\|\varepsilon_k^{L}\|_\infty\le\bar\varepsilon_L$
gives
\begin{equation}
\begin{aligned}
\|d_t\|_\infty
&\le
\sum_{k=1}^{t}(1-\tau)^{t-k}
\|\varepsilon_k^{L}\|_\infty\\
&\le
\bar\varepsilon_L\,
\frac{1-(1-\tau)^t}{\tau}.
\end{aligned}
\label{eq:app_lag_tracking_bound}
\end{equation}
The same derivation applies to direct storage along the same
realized online parameter sequence, with its own uniform
writeback-error bound. When LAG maintains a smaller uniform bound
throughout training, its target-tracking error bound decreases
accordingly.

\par
\endgroup

\clearpage

\section{Additional experimental results}
\label{app:additional_results}

\subsection{Main comparison in tabular form}
\label{app:main_results_table}

Table~\ref{tab:app_main_results} reports the final scores corresponding
to the main-text learning curves, using the budgets and aggregation
protocol in Appendix~\ref{app:protocol}. Each benchmark is averaged
equally over tasks within a seed and then over five seeds.
BRC-FP32 is the high-precision reference. The remaining baseline methods
are adapted within the same BRC training pipeline with FP8 persistent
storage, as in the main comparison.

\begin{table}[htbp]
\centering
\caption{Final performance corresponding to the main-text learning curves.
MT50 uses success rate; DMC-Hard and HB-Medium use normalized return.
Each entry is a five-seed mean with its 95\% confidence interval,
written as $\mu_{[\ell,u]}$. Higher is better.}
\label{tab:app_main_results}
\small
\begin{tabularx}{\linewidth}{@{}X c c c@{}}
\toprule
Method & MT50 & DMC-Hard & HB-Medium \\
 & 500K steps/task & 500K steps/task & 1M steps/task \\
\midrule
BRC-FP32
& $0.900_{[0.879,0.918]}$
& $0.680_{[0.662,0.696]}$
& $0.950_{[0.929,0.968]}$ \\

Independent SR
& $0.688_{[0.665,0.706]}$
& $0.412_{[0.393,0.427]}$
& $0.568_{[0.545,0.586]}$ \\

FP16RL
& $0.341_{[0.325,0.354]}$
& $0.282_{[0.267,0.293]}$
& $0.301_{[0.283,0.315]}$ \\

ECO
& $0.809_{[0.789,0.827]}$
& $0.448_{[0.430,0.464]}$
& $0.658_{[0.636,0.678]}$ \\

FlashOptim
& $0.016_{[0.004,0.027]}$
& $0.012_{[0.001,0.023]}$
& $0.014_{[0.001,0.027]}$ \\

MS-AMP O2 (FP8-LM)
& $0.134_{[0.113,0.154]}$
& $0.102_{[0.081,0.122]}$
& $0.068_{[0.045,0.091]}$ \\

COAT
& $0.113_{[0.094,0.132]}$
& $0.085_{[0.066,0.104]}$
& $0.139_{[0.118,0.160]}$ \\

Correlated Quantization
& $0.716_{[0.695,0.737]}$
& $0.368_{[0.348,0.388]}$
& $0.702_{[0.680,0.724]}$ \\

Signed-SR$_\epsilon$
& $0.780_{[0.766,0.797]}$
& $0.508_{[0.495,0.523]}$
& $0.612_{[0.598,0.629]}$ \\
\midrule
CoSR (ours)
& $0.907_{[0.892,0.925]}$
& $0.666_{[0.653,0.682]}$
& $0.943_{[0.928,0.960]}$ \\
\bottomrule
\end{tabularx}
\end{table}

\subsection{Baselines at original precision}
\label{app:original-precision}

The main experiments\ref{fig:learning-curves} and figure\ref{fig:memory tradeoff} compare baseline mechanisms under a common FP8
weight-storage setting. To complement this comparison, we evaluate FP16RL,
ECO, FlashOptim, MS-AMP O2, and COAT using their original precision
configurations on MT50, retaining their prescribed weight, optimizer, and
auxiliary-state formats. We use the same BRC architecture, batch size, update
frequency, and 500K-step per-task budget, with five random seeds.
Table~\ref{tab:app_original_precision} shows that CoSR still remains closest to
BRC-FP32 in success rate and achieves the best overall trade-off between
learning performance, GPU memory requirements, and update latency.

\begin{table}[htbp]
\centering
\caption{MT50 comparison with baselines at original precision
(500K steps per task). Success rates are five-seed means with
$95\%$ bootstrap confidence intervals, written as $\mu_{[\ell,u]}$.
State and peak memory are reported in GiB; latency is in milliseconds
per update. Methods marked $\dagger$ retain their FP8 configurations
as rounding references.}
\label{tab:app_original_precision}
\small
\setlength{\tabcolsep}{4pt}
\renewcommand{\arraystretch}{1.12}
\begin{tabularx}{\linewidth}{@{}X c c c c@{}}
\toprule
Method & \shortstack{MT50\\Success $\uparrow$}
& \shortstack{State\\GiB $\downarrow$}
& \shortstack{Peak\\GiB $\downarrow$}
& \shortstack{Latency\\ms $\downarrow$} \\
\midrule
BRC-FP32
& $0.900_{[0.879,0.918]}$ & 2.03 & 4.68 & 34.29 \\
Independent SR$^\dagger$
& $0.688_{[0.665,0.706]}$ & 0.53 & 1.75 & 20.08 \\
FP16RL
& $0.812_{[0.801,0.824]}$ & 1.53 & 4.35 & 32.31 \\
ECO
& $0.829_{[0.799,0.837]}$ & 1.66 & 2.88 & 33.23 \\
FlashOptim
& $0.216_{[0.193,0.233]}$ & 1.18 & 14.17 & 73.81 \\
MS-AMP O2 (FP8-LM)
& $0.564_{[0.541,0.588]}$ & 1.16 & 2.38 & 28.59 \\
COAT
& $0.368_{[0.340,0.383]}$ & 1.30 & 2.50 & 29.90 \\
Correlated Quantization$^\dagger$
& $0.716_{[0.695,0.737]}$ & 0.53 & 1.75 & 23.10 \\
Signed-SR$_\epsilon^\dagger$
& $0.780_{[0.766,0.797]}$ & 0.53 & 1.75 & 23.29 \\
\midrule
CoSR (ours)
& $0.907_{[0.892,0.925]}$ & 0.53 & 1.74 & 21.48 \\
\bottomrule
\end{tabularx}
\end{table}

\subsection{Memory and update latency}
\label{app:efficiency_table}

Table~\ref{tab:app_efficiency} provides absolute costs for the MT50
comparison. Persistent-state memory includes weights, optimizer states,
target states, scales, and any master or compensation states. Peak
memory additionally includes temporary training buffers. Update latency
is measured after warmup with device synchronization, excluding
compilation, environment interaction, and evaluation. We measure wall-clock time on MT50, including environment sampling, evaluation, and updates. Each setting runs independently on a single PRO 6000 Blackwell GPU, using the same training budget as the main
experiments. CoSR balances the success rate, GPU memory usage, and computational performance.

\begin{table}[htbp]
\centering
\caption{MT50 memory and update cost at matched architecture, batch size,
and update frequency. Lower is better for all four metrics.
Memory is reported in GiB ($2^{30}$ bytes); latency is in milliseconds
per update.}
\label{tab:app_efficiency}
\small
\begin{tabularx}{\linewidth}{@{}X c c c c@{}}
\toprule
Method & \shortstack{Persistent-state\\memory (GiB)}
       & \shortstack{Peak training\\memory (GiB)}
       & \shortstack{Update latency\\(ms)}
       & \shortstack{End-to-end\\time (h)} \\
\midrule
BRC-FP32                & 2.03 & 4.68  & 34.29 & 21.39 \\
Independent SR          & 0.53 & 1.75  & 20.08 & 13.37 \\
FP16RL                  & 1.03 & 3.85  & 27.57 & 18.48 \\
ECO                     & 0.53 & 1.75  & 22.57 & 16.32 \\
FlashOptim              & 0.66 & 13.65 & 68.85 & 36.34 \\
MS-AMP O2 (FP8-LM)      & 0.53 & 1.75  & 22.67 & 16.36 \\
COAT                    & 0.55 & 1.75  & 22.79 & 16.42 \\
Correlated Quantization & 0.53 & 1.75  & 23.10 & 16.55 \\
Signed-SR$_\epsilon$    & 0.53 & 1.75  & 23.29 & 16.63 \\
\midrule
CoSR (ours)             & 0.53 & 1.74  & 21.48 & 15.85 \\
\bottomrule
\end{tabularx}
\end{table}

\subsection{Capacity scaling under a memory budget}
\label{app:capacity_table}

Table~\ref{tab:app_capacity} records the configuration of the joint
165-task comparison. The comparison approximately matches peak JAX-allocated training
memory, using the BRC-FP32$_{4096}$ run as the budget reference. Scores are
reported separately for the three task groups. Main result figure is shown here. (Figure~\ref{fig:scaling})

\begin{table}[htbp]
\centering
\caption{Joint training on 165 tasks.}
\label{tab:app_capacity}
\small
\begin{tabularx}{\linewidth}{@{}Xcccc@{}}
\toprule
Quantity & BRC-FP32$_{4096}$ & BRC-FP32$_{8192}$ & Independent SR & CoSR \\
\midrule
Critic width & 4096 & 8192 & 8192 & 8192 \\
Critic parameter count & 136{,}156{,}522 & 540{,}743{,}018 & 540{,}743{,}018 & 540{,}743{,}018 \\
Total trainable parameter count & 136{,}325{,}778 & 540{,}912{,}274 & 540{,}912{,}274 & 540{,}912{,}274 \\
Environment steps per task & 1M & 1M & 1M & 1M \\
Total training interactions per seed & 165M & 165M & 165M & 165M \\
Persistent-state memory (GiB) & 2.03 & 8.06 & 2.03 & 2.03 \\
Peak training memory (GiB) & 4.68 & 12.57 & 4.65 & 4.65 \\
End-to-end time (h) & 32.3 & 81.7 & 43.8 & 52.4 \\
\midrule
MT50 score (50 tasks) & $0.77_{[0.76,0.78]}$ & $0.89_{[0.87,0.91]}$ & $0.72_{[0.71,0.74]}$ & $0.88_{[0.87,0.90]}$ \\
DMC score (30 tasks) & $0.51_{[0.49,0.52]}$ & $0.64_{[0.63,0.65]}$ & $0.49_{[0.47,0.51]}$ & $0.65_{[0.63,0.67]}$ \\
ShadowHand score (85 tasks) & $0.72_{[0.71,0.73]}$ & $0.84_{[0.82,0.85]}$ & $0.69_{[0.67,0.70]}$ & $0.83_{[0.81,0.84]}$ \\
\bottomrule
\end{tabularx}
\end{table}

\begingroup

\subsection{Cross-algorithm evaluation}
\label{app:revision-single-task}

\paragraph{TD-MPC2.}
We integrate CoSR into model-based TD-MPC2 and evaluate it on five
individual tasks from MetaWorld and DMC.
Table~\ref{tab:revision-single-tdmpc2} reports means and 95\% bootstrap
confidence intervals over 5 random seeds. These results demonstrate
CoSR's effectiveness in model-based reinforcement learning.

\begin{table}[htbp]
\centering
\caption{Single-task TD-MPC2 results on MetaWorld
and DMC. Entries are five-seed means with $95\%$ bootstrap confidence
intervals, written as $\mu_{[\ell,u]}$.
Success rates are reported on a 0--1 scale.}
\label{tab:revision-single-tdmpc2}
\small
\setlength{\tabcolsep}{4pt}
\renewcommand{\arraystretch}{1.12}
\begin{tabularx}{\linewidth}{@{}X c c c@{}}
\toprule
Task & Metric & TD-MPC2-FP32 & CoSR-TD-MPC2 \\
\midrule
Reach & Success rate $\uparrow$
& $1.000_{[1.000,1.000]}$ & $1.000_{[1.000,1.000]}$ \\
Push & Success rate $\uparrow$
& $0.900_{[0.700,1.000]}$ & $1.000_{[1.000,1.000]}$ \\
Cartpole Swingup & Episode return $\uparrow$
& $876.07_{[866.00,882.00]}$ & $860.00_{[851.70,865.78]}$ \\
Finger Spin & Episode return $\uparrow$
& $984.63_{[982.10,989.10]}$ & $990.00_{[986.90,994.25]}$ \\
Cheetah Run & Episode return $\uparrow$
& $757.60_{[593.80,856.90]}$ & $760.00_{[596.14,843.45]}$ \\
\bottomrule
\end{tabularx}%

\end{table}

\paragraph{PPO.}
We also evaluate CoSR in single-task PPO experiments.
Averaged over 5 random seeds, CoSR achieves results comparable to
full-precision PPO (Table~\ref{tab:revision-single-ppo}), demonstrating
that its improvement is not limited to one framework.

\begin{table}[htbp]
\centering
\caption{Single-task PPO results, averaged over
5 random seeds. Entries are written as $\mu_{[\ell,u]}$;
success rates are reported on a 0--1 scale.}
\label{tab:revision-single-ppo}
\small
\setlength{\tabcolsep}{4pt}
\renewcommand{\arraystretch}{1.12}
\begin{tabularx}{\linewidth}{@{}X c c c@{}}
\toprule
Task & Metric & PPO-FP32 & CoSR-PPO \\
\midrule
Push & Success rate $\uparrow$
& $1.000_{[1.000,1.000]}$ & $0.960_{[0.920,1.000]}$ \\
Door Open & Success rate $\uparrow$
& $1.000_{[1.000,1.000]}$ & $1.000_{[1.000,1.000]}$ \\
Peg Insert Side & Success rate $\uparrow$
& $0.920_{[0.900,0.960]}$ & $0.940_{[0.900,0.980]}$ \\
\bottomrule
\end{tabularx}%

\end{table}

\par
\endgroup

\begingroup

\subsection{Effect of block size and channel pairing}
\label{app:revision-block-pairing}

We evaluate block size and channel pairing on MT50.
Tables~\ref{tab:revision-block-size}
and~\ref{tab:revision-channel-pairing} report success rates
on a 0--1 scale as five-seed means with $95\%$ bootstrap
confidence intervals, written as $\mu_{[\ell,u]}$.
End-to-end time includes environment sampling, evaluation,
and updates.

\par\medskip
\noindent
\begin{minipage}[t]{0.49\linewidth}
\vspace{0pt}
\centering
\captionof{table}{Block size on MT50.}
\label{tab:revision-block-size}
\small
\setlength{\tabcolsep}{3pt}
\renewcommand{\arraystretch}{1.12}
\begin{tabularx}{\linewidth}{@{}X c c@{}}
\toprule
Block size
& \shortstack{MT50\\Success $\uparrow$}
& \shortstack{Time\\h $\downarrow$} \\
\midrule
$2\times2$ (default)
& $0.907_{[0.892,0.925]}$ & 15.85 \\
$4\times4$
& $0.903_{[0.884,0.917]}$ & 18.60 \\
$8\times8$
& $0.912_{[0.903,0.928]}$ & 20.56 \\
\bottomrule
\end{tabularx}
\end{minipage}
\hfill
\begin{minipage}[t]{0.49\linewidth}
\vspace{0pt}
\centering
\captionof{table}{Channel pairing on MT50.}
\label{tab:revision-channel-pairing}
\small
\setlength{\tabcolsep}{3pt}
\renewcommand{\arraystretch}{1.12}
\begin{tabularx}{\linewidth}{@{}X c c@{}}
\toprule
Pairing
& \shortstack{MT50\\Success $\uparrow$}
& \shortstack{Time\\h $\downarrow$} \\
\midrule
Adjacent (default)
& $0.907_{[0.892,0.925]}$ & 15.85 \\
Random
& $0.883_{[0.865,0.914]}$ & 16.76 \\
Correlation-based
& $0.901_{[0.884,0.915]}$ & 16.54 \\
\bottomrule
\end{tabularx}
\end{minipage}
\par\medskip

\paragraph{Block size.}
We compare $2\times2$, $4\times4$, and $8\times8$ blocks.
The larger blocks use the shared-uniform XOR construction
described in Appendix~\ref{app:cosr_weight}, preserving each
element's SR marginal through row and column flips.
Mean success rates range from $90.3\%$ to $91.2\%$ across
these configurations.
The $8\times8$ setting achieves the highest mean success rate,
exceeding the default by $0.5$ percentage points, while
increasing end-to-end time by $29.72\%$.
The $2\times2$ block is the smallest rectangle supporting
both forward and backward pairing, with an analytical
coupling rule requiring one uniform random draw and two
inner-product sign checks per block.
Its performance and lower runtime support its use as
the default configuration.

\paragraph{Channel pairing.}
We compare adjacent, random, and correlation-based pairings
while retaining the joint rounding rule within each
$2\times2$ block.
Random pairs are determined at initialization and then fixed.
Correlation-based pairs are obtained by greedy matching
using absolute normalized correlations from the forward
activations and backward gradients of the first training
batch, and remain fixed thereafter.
Proposition~1 applies to each predetermined partition using
the actual inner products of the paired channels.
Among the three tested schemes, adjacent pairing achieves
the highest mean success rate and the shortest end-to-end
time. It also avoids the additional correlation matching
and channel reordering required by alternative schemes.
These results support fixed adjacent pairing as a practical
default that balances performance and execution cost.

\par
\endgroup

%% file: main.bib
@article{yu2020gradient,
  title={Gradient surgery for multi-task learning},
  author={Yu, Tianhe and Kumar, Saurabh and Gupta, Abhishek and Levine, Sergey and Hausman, Karol and Finn, Chelsea},
  journal={Advances in neural information processing systems},
  volume={33},
  pages={5824--5836},
  year={2020}
}

@article{sun2022paco,
  title={Paco: Parameter-compositional multi-task reinforcement learning},
  author={Sun, Lingfeng and Zhang, Haichao and Xu, Wei and Tomizuka, Masayoshi},
  journal={Advances in Neural Information Processing Systems},
  volume={35},
  pages={21495--21507},
  year={2022}
}

@article{nauman2026bigger,
  title={Bigger, regularized, categorical: High-capacity value functions are efficient multi-task learners},
  author={Nauman, Michal and Cygan, Marek and Sferrazza, Carmelo and Kumar, Aviral and Abbeel, Pieter},
  journal={Advances in Neural Information Processing Systems},
  volume={38},
  pages={50818--50858},
  year={2026}
}

@article{micikevicius2017mixed,
  title={Mixed precision training},
  author={Micikevicius, Paulius and Narang, Sharan and Alben, Jonah and Diamos, Gregory and Elsen, Erich and Garcia, David and Ginsburg, Boris and Houston, Michael and Kuchaiev, Oleksii and Venkatesh, Ganesh and others},
  journal={arXiv preprint arXiv:1710.03740},
  year={2017}
}

@article{wang2018training,
  title={Training deep neural networks with 8-bit floating point numbers},
  author={Wang, Naigang and Choi, Jungwook and Brand, Daniel and Chen, Chia-Yu and Gopalakrishnan, Kailash},
  journal={Advances in neural information processing systems},
  volume={31},
  year={2018}
}

@article{dettmers20218,
  title={8-bit optimizers via block-wise quantization},
  author={Dettmers, Tim and Lewis, Mike and Shleifer, Sam and Zettlemoyer, Luke},
  journal={arXiv preprint arXiv:2110.02861},
  year={2021}
}

@article{peng2023fp8,
  title={Fp8-lm: Training fp8 large language models},
  author={Peng, Houwen and Wu, Kan and Wei, Yixuan and Zhao, Guoshuai and Yang, Yuxiang and Liu, Ze and Xiong, Yifan and Yang, Ziyue and Ni, Bolin and Hu, Jingcheng and others},
  journal={arXiv preprint arXiv:2310.18313},
  year={2023}
}

@inproceedings{xi2025coat,
  title={COAT: Compressing optimizer states and activations for memory-efficient FP8 training},
  author={Xi, Haocheng and Cai, Han and Zhu, Ligeng and Lu, Yao and Keutzer, Kurt and Chen, Jianfei and Han, Song},
  booktitle={International Conference on Learning Representations},
  volume={2025},
  pages={42989--43011},
  year={2025}
}

@article{zamirai2020revisiting,
  title={Revisiting bfloat16 training},
  author={Zamirai, Pedram and Zhang, Jian and Aberger, Christopher R and De Sa, Christopher},
  journal={arXiv preprint arXiv:2010.06192},
  year={2020}
}

@article{nikdan2026eco,
  title={ECO: Quantized Training without Full-Precision Master Weights},
  author={Nikdan, Mahdi and Zandieh, Amir and Alistarh, Dan and Mirrokni, Vahab},
  journal={arXiv preprint arXiv:2601.22101},
  year={2026}
}

@article{ortiz2026flashoptim,
  title={FlashOptim: Optimizers for Memory-Efficient Training},
  author={Ortiz, Jose Javier Gonzalez and Gupta, Abhay and Rinard, Christopher and Blalock, Davis},
  journal={arXiv preprint arXiv:2602.23349},
  year={2026}
}

@inproceedings{bjorck2021low,
  title={Low-precision reinforcement learning: running soft actor-critic in half precision},
  author={Bj{\"o}rck, Johan and Chen, Xiangyu and De Sa, Christopher and Gomes, Carla P and Weinberger, Kilian},
  booktitle={International Conference on Machine Learning},
  pages={980--991},
  year={2021},
  organization={PMLR}
}

@article{krishnan2019quarl,
  title={Quarl: Quantization for fast and environmentally sustainable reinforcement learning},
  author={Krishnan, Srivatsan and Lam, Maximilian and Chitlangia, Sharad and Wan, Zishen and Barth-Maron, Gabriel and Faust, Aleksandra and Reddi, Vijay Janapa},
  journal={arXiv preprint arXiv:1910.01055},
  year={2019}
}

@article{xi2026jet,
  title={Jet-RL: Enabling on-policy FP8 reinforcement learning with unified training and rollout precision flow},
  author={Xi, Haocheng and Ruan, Charlie and Liao, Peiyuan and Lin, Yujun and Cai, Han and Zhao, Yilong and Yang, Shuo and Keutzer, Kurt and Han, Song and Zhu, Ligeng},
  journal={arXiv preprint arXiv:2601.14243},
  year={2026}
}

@inproceedings{suresh2022correlated,
  title={Correlated quantization for distributed mean estimation and optimization},
  author={Suresh, Ananda Theertha and Sun, Ziteng and Ro, Jae and Yu, Felix},
  booktitle={International Conference on Machine Learning},
  pages={20856--20876},
  year={2022},
  organization={PMLR}
}

@article{xia2022influence,
  title={On the influence of stochastic roundoff errors and their bias on the convergence of the gradient descent method with low-precision floating-point computation},
  author={Xia, Lu and Massei, Stefano and Hochstenbach, Michiel E and Koren, Barry},
  journal={arXiv preprint arXiv:2202.12276},
  year={2022}
}

@article{croci2022stochastic,
  title={Stochastic rounding: implementation, error analysis and applications},
  author={Croci, Matteo and Fasi, Massimiliano and Higham, Nicholas J and Mary, Theo and Mikaitis, Mantas},
  journal={Royal Society Open Science},
  volume={9},
  number={3},
  pages={211631},
  year={2022}
}

@inproceedings{yu2020meta,
  title={Meta-world: A benchmark and evaluation for multi-task and meta reinforcement learning},
  author={Yu, Tianhe and Quillen, Deirdre and He, Zhanpeng and Julian, Ryan and Hausman, Karol and Finn, Chelsea and Levine, Sergey},
  booktitle={Conference on robot learning},
  pages={1094--1100},
  year={2020},
  organization={PMLR}
}

@article{tassa2018deepmind,
  title={Deepmind control suite},
  author={Tassa, Yuval and Doron, Yotam and Muldal, Alistair and Erez, Tom and Li, Yazhe and Casas, Diego de Las and Budden, David and Abdolmaleki, Abbas and Merel, Josh and Lefrancq, Andrew and others},
  journal={arXiv preprint arXiv:1801.00690},
  year={2018}
}

@article{sferrazza2024humanoidbench,
  title={Humanoidbench: Simulated humanoid benchmark for whole-body locomotion and manipulation},
  author={Sferrazza, Carmelo and Huang, Dun-Ming and Lin, Xingyu and Lee, Youngwoon and Abbeel, Pieter},
  journal={arXiv preprint arXiv:2403.10506},
  year={2024}
}

@article{huang2021generalization,
  title={Generalization in dexterous manipulation via geometry-aware multi-task learning},
  author={Huang, Wenlong and Mordatch, Igor and Abbeel, Pieter and Pathak, Deepak},
  journal={arXiv preprint arXiv:2111.03062},
  year={2021}
}

@article{kingma2014adam,
  title={Adam: A method for stochastic optimization},
  author={Kingma, Diederik P and Ba, Jimmy},
  journal={arXiv preprint arXiv:1412.6980},
  year={2014}
}

@article{loshchilov2017decoupled,
  title={Decoupled weight decay regularization},
  author={Loshchilov, Ilya and Hutter, Frank},
  journal={arXiv preprint arXiv:1711.05101},
  year={2017}
}

@inproceedings{haarnoja2018soft,
  title={Soft actor-critic: Off-policy maximum entropy deep reinforcement learning with a stochastic actor},
  author={Haarnoja, Tuomas and Zhou, Aurick and Abbeel, Pieter and Levine, Sergey},
  booktitle={International conference on machine learning},
  pages={1861--1870},
  year={2018},
  organization={Pmlr}
}

@article{kahan1965pracniques,
  title={Pracniques: further remarks on reducing truncation errors},
  author={Kahan, William},
  journal={Communications of the ACM},
  volume={8},
  number={1},
  pages={40},
  year={1965},
  publisher={ACM New York, NY, USA}
}

@article{agarwal2021deep,
  title={Deep reinforcement learning at the edge of the statistical precipice},
  author={Agarwal, Rishabh and Schwarzer, Max and Castro, Pablo Samuel and Courville, Aaron C and Bellemare, Marc},
  journal={Advances in neural information processing systems},
  volume={34},
  pages={29304--29320},
  year={2021}
}

@inproceedings{gupta2015deep,
  title={Deep learning with limited numerical precision},
  author={Gupta, Suyog and Agrawal, Ankur and Gopalakrishnan, Kailash and Narayanan, Pritish},
  booktitle={International conference on machine learning},
  pages={1737--1746},
  year={2015},
  organization={PMLR}
}

@article{micikevicius2022fp8,
  title={Fp8 formats for deep learning},
  author={Micikevicius, Paulius and Stosic, Dusan and Burgess, Neil and Cornea, Marius and Dubey, Pradeep and Grisenthwaite, Richard and Ha, Sangwon and Heinecke, Alexander and Judd, Patrick and Kamalu, John and others},
  journal={arXiv preprint arXiv:2209.05433},
  year={2022}
}

@article{sun2019hybrid,
  title={Hybrid 8-bit floating point (HFP8) training and inference for deep neural networks},
  author={Sun, Xiao and Choi, Jungwook and Chen, Chia-Yu and Wang, Naigang and Venkataramani, Swagath and Srinivasan, Vijayalakshmi Viji and Cui, Xiaodong and Zhang, Wei and Gopalakrishnan, Kailash},
  journal={Advances in neural information processing systems},
  volume={32},
  year={2019}
}

@article{rouhani2023microscaling,
  title={Microscaling data formats for deep learning},
  author={Rouhani, Bita Darvish and Zhao, Ritchie and More, Ankit and Hall, Mathew and Khodamoradi, Alireza and Deng, Summer and Choudhary, Dhruv and Cornea, Marius and Dellinger, Eric and Denolf, Kristof and others},
  journal={arXiv preprint arXiv:2310.10537},
  year={2023}
}

@article{lillicrap2015continuous,
  title={Continuous control with deep reinforcement learning},
  author={Lillicrap, Timothy P and Hunt, Jonathan J and Pritzel, Alexander and Heess, Nicolas and Erez, Tom and Tassa, Yuval and Silver, David and Wierstra, Daan},
  journal={arXiv preprint arXiv:1509.02971},
  year={2015}
}

@inproceedings{fujimoto2018addressing,
  title={Addressing function approximation error in actor-critic methods},
  author={Fujimoto, Scott and Hoof, Herke and Meger, David},
  booktitle={International conference on machine learning},
  pages={1587--1596},
  year={2018},
  organization={Pmlr}
}

@article{van2018deep,
  title={Deep reinforcement learning and the deadly triad},
  author={Van Hasselt, Hado and Doron, Yotam and Strub, Florian and Hessel, Matteo and Sonnerat, Nicolas and Modayil, Joseph},
  journal={arXiv preprint arXiv:1812.02648},
  year={2018}
}

@article{nauman2024bigger,
  title={Bigger, regularized, optimistic: scaling for compute and sample efficient continuous control},
  author={Nauman, Michal and Ostaszewski, Mateusz and Jankowski, Krzysztof and Mi{\l}o{\'s}, Piotr and Cygan, Marek},
  journal={Advances in neural information processing systems},
  volume={37},
  pages={113038--113071},
  year={2024}
}

@inproceedings{lyle2023understanding,
  title={Understanding plasticity in neural networks},
  author={Lyle, Clare and Zheng, Zeyu and Nikishin, Evgenii and Pires, Bernardo Avila and Pascanu, Razvan and Dabney, Will},
  booktitle={International conference on machine learning},
  pages={23190--23211},
  year={2023},
  organization={PMLR}
}

@inproceedings{nikishin2022primacy,
  title={The primacy bias in deep reinforcement learning},
  author={Nikishin, Evgenii and Schwarzer, Max and D’Oro, Pierluca and Bacon, Pierre-Luc and Courville, Aaron},
  booktitle={International conference on machine learning},
  pages={16828--16847},
  year={2022},
  organization={PMLR}
}

@inproceedings{silver2014deterministic,
  title={Deterministic policy gradient algorithms},
  author={Silver, David and Lever, Guy and Heess, Nicolas and Degris, Thomas and Wierstra, Daan and Riedmiller, Martin},
  booktitle={International conference on machine learning},
  pages={387--395},
  year={2014},
  organization={Pmlr}
}

@inproceedings{hendawy2024multi,
  title={Multi-task reinforcement learning with mixture of orthogonal experts},
  author={Hendawy, Ahmed and Peters, Jan and D'Eramo, Carlo},
  booktitle={International Conference on Learning Representations},
  volume={2024},
  pages={6344--6365},
  year={2024}
}

@article{kong2025mastering,
  title={Mastering massive multi-task reinforcement learning via mixture-of-expert decision transformer},
  author={Kong, Yilun and Ma, Guozheng and Zhao, Qi and Wang, Haoyu and Shen, Li and Wang, Xueqian and Tao, Dacheng},
  journal={arXiv preprint arXiv:2505.24378},
  year={2025}
}

@article{mclean2025multi,
  title={Multi-task reinforcement learning enables parameter scaling},
  author={McLean, Reginald and Chatzaroulas, Evangelos and Terry, Jordan and Woungang, Isaac and Farsad, Nariman and Castro, Pablo Samuel},
  journal={arXiv preprint arXiv:2503.05126},
  year={2025}
}

@article{tunyasuvunakool2020dm_control,
  title={dm\_control: Software and tasks for continuous control},
  author={Tunyasuvunakool, Saran and Muldal, Alistair and Doron, Yotam and Liu, Siqi and Bohez, Steven and Merel, Josh and Erez, Tom and Lillicrap, Timothy and Heess, Nicolas and Tassa, Yuval},
  journal={Software Impacts},
  volume={6},
  pages={100022},
  year={2020},
  publisher={Elsevier}
}

@inproceedings{todorov2012mujoco,
  title={Mujoco: A physics engine for model-based control},
  author={Todorov, Emanuel and Erez, Tom and Tassa, Yuval},
  booktitle={2012 IEEE/RSJ international conference on intelligent robots and systems},
  pages={5026--5033},
  year={2012},
  organization={IEEE}
}

@article{ba2016layer,
  title={Layer normalization},
  author={Ba, Jimmy Lei and Kiros, Jamie Ryan and Hinton, Geoffrey E},
  journal={arXiv preprint arXiv:1607.06450},
  year={2016}
}

@article{calli2015benchmarking,
  title={Benchmarking in manipulation research: Using the Yale-CMU-Berkeley object and model set},
  author={Calli, Berk and Walsman, Aaron and Singh, Arjun and Srinivasa, Siddhartha and Abbeel, Pieter and Dollar, Aaron M},
  journal={IEEE Robotics \& Automation Magazine},
  volume={22},
  number={3},
  pages={36--52},
  year={2015},
  publisher={IEEE}
}

@inproceedings{brahmbhatt2019contactdb,
  title={Contactdb: Analyzing and predicting grasp contact via thermal imaging},
  author={Brahmbhatt, Samarth and Ham, Cusuh and Kemp, Charles C and Hays, James},
  booktitle={2019 IEEE/CVF Conference on Computer Vision and Pattern Recognition (CVPR)},
  pages={8701--8711},
  year={2019},
  organization={IEEE}
}

@article{yang2020multi,
  title={Multi-task reinforcement learning with soft modularization},
  author={Yang, Ruihan and Xu, Huazhe and Wu, Yi and Wang, Xiaolong},
  journal={Advances in Neural Information Processing Systems},
  volume={33},
  pages={4767--4777},
  year={2020}
}

@inproceedings{sodhani2021multi,
  title={Multi-task reinforcement learning with context-based representations},
  author={Sodhani, Shagun and Zhang, Amy and Pineau, Joelle},
  booktitle={International conference on machine learning},
  pages={9767--9779},
  year={2021},
  organization={PMLR}
}

@article{shao2024deepseekmath,
  title={Deepseekmath: Pushing the limits of mathematical reasoning in open language models},
  author={Shao, Zhihong and Wang, Peiyi and Zhu, Qihao and Xu, Runxin and Song, Junxiao and Bi, Xiao and Zhang, Haowei and Zhang, Mingchuan and Li, YK and Wu, Yang and others},
  journal={arXiv preprint arXiv:2402.03300},
  year={2024}
}

@article{yao2022webshop,
  title={Webshop: Towards scalable real-world web interaction with grounded language agents},
  author={Yao, Shunyu and Chen, Howard and Yang, John and Narasimhan, Karthik},
  journal={Advances in Neural Information Processing Systems},
  volume={35},
  pages={20744--20757},
  year={2022}
}

@misc{SchraderSokoban2018,
  author = {Schrader, Max-Philipp B.},
  title = {gym-sokoban},
  year = {2018},
  publisher = {GitHub},
  journal = {GitHub repository},
  howpublished = {\url{https://github.com/mpSchrader/gym-sokoban}},
  commit = {#CommitId}
}

@article{ozkara2025stochastic,
  title={Stochastic rounding for llm training: Theory and practice},
  author={Ozkara, Kaan and Yu, Tao and Park, Youngsuk},
  journal={arXiv preprint arXiv:2502.20566},
  year={2025}
}
